\documentclass[letterpaper]{article}
\usepackage[preprint]{aaai2027}
\usepackage[hyphens]{url}
\usepackage{graphicx}
\usepackage{natbib}
\usepackage{caption}
\usepackage{amsmath}
\usepackage{amssymb}
\usepackage{amsthm}
\usepackage{booktabs}
\usepackage{xcolor}
\usepackage{array}
\usepackage{flafter}
\newtheorem{proposition}{Proposition}

\begin{document}

\title{Tracing What LoRA Learns in Continual Biomedical Vision-Language Adaptation}

\author{
Zhengshan Wang\textsuperscript{1},
Yingxu Wang\textsuperscript{2},
Yang Zhang\textsuperscript{3},
Xinxin Wang\textsuperscript{4}\thanks{Corresponding author: xinxinwang1024@gmail.com},
Yuchao Hou\textsuperscript{5}
}
\affiliations{
\textsuperscript{1}Karolinska Institutet\\
\textsuperscript{2}University of Jinan\\
\textsuperscript{3}University of Macau\\
\textsuperscript{4}Shenzhen University\\
\textsuperscript{5}Shanxi Key Laboratory of Cryptography and Data Security,\\
School of Computer Science and Artificial Intelligence, Shanxi Normal University\\
xinxinwang1024@gmail.com, yuchaohou@126.com
}

\maketitle

\begin{abstract}
Continual biomedical vision-language models must acquire new imaging tasks even
after earlier patient images become unavailable. Task-specific prompts,
adapters, and experts can isolate interference, but often enlarge the model
state or inference path as tasks accumulate. Reusing one visual LoRA instead
keeps the trainable parameter count and inference architecture fixed. Existing
continual LoRA methods mainly regularize its factors or derive update
subspaces from historical features and gradients. These constraints may locate
historical feature directions without recording the LoRA correction learned
there, leaving domain-specific adaptation vulnerable to unobserved drift.
We introduce LoRA Residual Memory (LRM), which pairs class-aggregated
historical activations with their LoRA residuals: each
activation locates domain-relevant internal context, while its residual records
the learned correction. Historical support directly constrains this relation,
and transient pre-update feature support stabilizes incoming samples. Residual
Calibration addresses remaining mismatch after optimization. LRM thereby
provides residual-level dual support for continual biomedical VLM adaptation.
It retains one fixed-size LoRA without old
images or previous-model copies. Among the evaluated continual methods, LRM
attains the highest final accuracy in all five QuiltNet orders and the highest
average across the evaluated BiomedCLIP stream stages.
\end{abstract}

\begin{figure}[!t]
\centering
\includegraphics[width=\columnwidth]{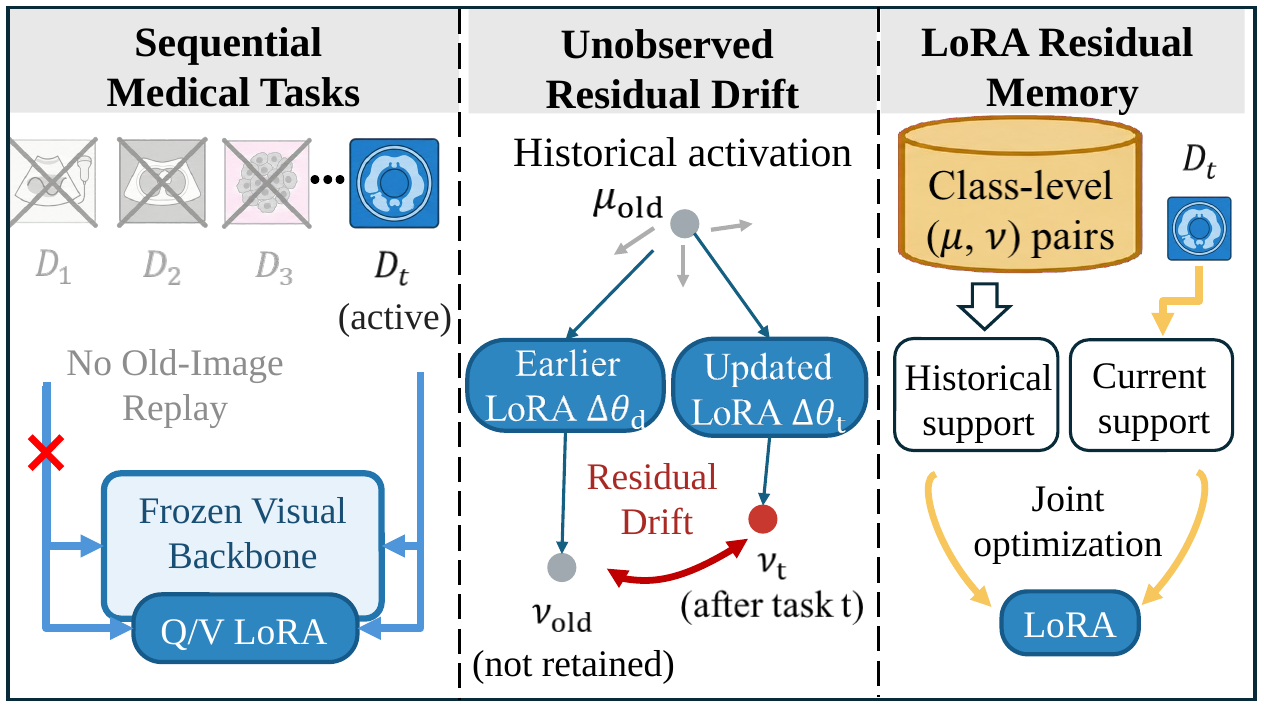}
\caption{Motivation for LRM. Tasks $D_1,\ldots,D_t$ arrive sequentially, while
crossed images are unavailable. Q/V denote the query/value projections of one
shared LoRA. $\boldsymbol{\mu}_{\mathrm{old}}$ records historical context,
$\boldsymbol{\nu}_{\mathrm{old}}$ its learned correction, and its change to
$\boldsymbol{\nu}_t$ residual drift. LRM preserves these pairs together with
temporary current support.}
\label{fig:lrm_intro}
\end{figure}

\section{Introduction}

Biomedical recognition spans heterogeneous modalities, acquisition protocols,
and diagnostic tasks~\cite{yang2023medmnist}. Vision-language models, or VLMs,
provide a shared starting point by connecting visual representations with
reusable text prototypes~\cite{radford2021learning,zhang2023biomedclip}.
Clinical deployment requires sequential adaptation as new data
sources arrive, while earlier patient images may become inaccessible because
of consent, retention, or governance constraints~\cite{gc2tmi2024,ccsi2024}.
We study supervised, task-aware adaptation: labeled biomedical tasks arrive
sequentially, old images cannot be retained, and the relevant class set is
known at inference. The model must learn each task without joint retraining or
erasing earlier knowledge~\cite{mccloskey1989catastrophic}.
This setting reflects biomedical systems that are successively adapted to
radiology, pathology, retinal imaging, and blood-cell recognition as new data
become available. Their distinct modalities and label spaces require new
visual knowledge to be learned without losing corrections acquired for earlier
tasks.

Existing approaches protect earlier tasks by retaining different forms of
state. Medical continual learners preserve subnetworks, synthesize class
impressions, consolidate foundation-model learners, or rehearse selected
samples~\cite{gc2tmi2024,ccsi2024,crcl2025,rbaca2025}. Continual vision and
vision-language methods instead isolate tasks with prompts or expanding
adapter experts~\cite{wang2022s,smith2023coda,yu2024boosting}, while CLAP4CLIP
and MG-CLIP preserve task distributions or cross-modal structure
~\cite{jha2024clap,huang2025mind}. Replay requires retained samples or an
additional synthesis mechanism, whereas task-isolated prompts and experts
accumulate adaptation state and may require task selection at inference.
Distribution and cross-modal constraints avoid some of these costs, but
preserve earlier adaptation indirectly through model outputs. These trade-offs
leave an important need unresolved: preserving task-specific visual behavior
without old images, a growing set of task modules, or full model copies.

Continual LoRA methods avoid full model copies by controlling how the
low-rank update changes. InfLoRA constructs task subspaces outside previous
gradient directions; PLAN allocates sensitivity-based task bases; EWC-LoRA
penalizes changes to important low-rank parameters; KeepLoRA restricts updates
using pretrained-weight and prior-feature subspaces; and DualLoRA combines
orthogonal and residual branches
~\cite{liang2024inflora,wang2025plan,zheng2026revisiting,luo2026keeplora,chen2026duallora}.
These methods determine where or how LoRA may update. Once old images are
unavailable, however, their objectives do not evaluate the updated LoRA on
representative historical internal activations. Parameter proximity or
subspace separation can therefore hold while the query and value residuals
produced at those activations still change. This unobserved residual drift can
propagate through later visual blocks, displace the final representation, and
reduce its classification margin.

Functional regularization suggests preserving behavior at selected inputs,
but existing formulations operate at a different level. LwF matches model
outputs only on current-task images, whereas FRCL and FROMP preserve
task-level predictive functions at inducing or memorable inputs
~\cite{li2017learning,titsias2020functional,pan2020fromp}. Current-task output
matching cannot expose historical activation directions, while predictive
function matching does not identify or directly preserve the internal
correction learned by a shared visual LoRA. The missing preservation unit is
therefore not another parameter set or final prediction, but the LoRA response
at a representative historical context: the activation records where the
adapter was used, and its residual records what domain-specific correction was
learned there.

LoRA Residual Memory (LRM), illustrated in Figure~\ref{fig:lrm_intro}, makes
this internal correction the unit of continual preservation. LRM stores compact
class-level activation--residual pairs that record both where a historical task
used LoRA and what domain-specific correction LoRA produced there. Later tasks
directly constrain the same shared LoRA to retain these corrections, while
temporary pre-update outputs stabilize its adaptation to current data. This
dual support addresses a key limitation of parameter and subspace constraints:
the update may remain close or follow an allowed direction while its response
to historical activations still drifts. Residual Calibration further reduces
the remaining historical mismatch after training. LRM therefore preserves
task-relevant internal behavior without old images, previous-model copies,
task-specific parameters, or changes to the inference graph; only a compact
nonparametric memory grows with the task stream.

This work makes three contributions:
\begin{enumerate}
    \item LRM introduces internal residual preservation for continual visual
    LoRA. Compact activation--residual pairs retain both the historical context
    and the domain-specific correction learned in that context, rather than
    protecting adaptation only through parameters, subspaces, or predictions.
    \item LRM combines persistent historical support with transient
    current-task support for complementary stability. Residual Calibration
    reduces remaining stored-point mismatch, and a local bound separates this
    mismatch from activation coverage and upstream activation drift.
    \item Experiments provide paired-seed, same-backbone comparisons on
    BiomedCLIP and QuiltNet across five task orders, together with factorial
    ablations and explicit accounting of trainable and stored state.
\end{enumerate}

\section{Related Work}
\subsection{Continual Learning in Medical Imaging}

Continual learning protects parameters, stored examples, or task-specific
capacity~\cite{kirkpatrick2017overcoming,rebuffi2017icarl,rusu2016progressive}.
Medical variants combine pruning and distillation (GC2), data-free learning
(CCSI), foundation models (CRCL), or replay with active learning (RBACA)
~\cite{gc2tmi2024,ccsi2024,crcl2025,rbaca2025}. They address biomedical data
constraints but preserve parameters, examples, or task-specific capacity rather
than the internal function of a repeatedly updated LoRA.

\subsection{Continual Vision-Language and LoRA Adaptation}

Capacity-isolation methods use domain or composed prompts, routed experts, or
task-specific probabilistic adapters
~\cite{wang2022s,smith2023coda,yu2024boosting,jha2024clap}. MG-CLIP preserves
the modality gap and combines CLIP and visual-space scores
~\cite{huang2025mind}. These approaches organize task capacity, routing, or
output combination.

CL-LoRA combines task-shared and task-specific low-rank adapters using
distillation and gradient reassignment~\cite{he2025cllora}. Other continual
LoRA methods control residual updates: InfLoRA excludes prior-gradient
directions, PLAN allocates bases by perturbation sensitivity, EWC-LoRA
Fisher-regularizes the low-rank update, KeepLoRA restricts updates to a
residual subspace, and DualLoRA coordinates orthogonal and residual branches
~\cite{hu2022lora,liang2024inflora,wang2025plan,zheng2026revisiting,
luo2026keeplora,chen2026duallora}. Their constraints target parameters,
gradients, subspaces, or branches; LRM instead preserves the LoRA residual at a
historical internal activation.

\subsection{Functional Preservation in Continual Learning}

Functional regularization pairs supports with model outputs. FRCL stores
inducing inputs and posterior beliefs, FROMP regularizes predictions at
historical inputs, and LwF distills old predictions on current samples
~\cite{titsias2020functional,pan2020fromp,li2017learning}. Their protected
values remain task-level predictions or posteriors, and current-only support
omits historical activation directions.

LRM instead stores a historical activation as the input to the shared LoRA
residual map and its joint query/value residual as the target. It preserves the
internal correction rather than parameter motion or model outputs alone.

\section{Method}
\label{sec:method}

\subsection{Problem Definition}
\label{sec:problem}

Tasks $\{D_1,\ldots,D_T\}$ arrive sequentially. Task $D_t$ contains labeled
training set $\mathcal{X}_t$, $C_t$ classes, and label function $y_t$. Stage
$t$ may access only $\mathcal{X}_t$; earlier images are unavailable, and
evaluation covers every task observed so far. Task identity selects the
relevant class set at inference.

Let $f_{\mathrm{text}}$ be the frozen text encoder. For each task, one
task-specific template and four shared medical templates define five prompt
functions $\{\pi_{t,g}\}_{g=1}^{5}$. Their normalized embeddings are averaged
and normalized once:
\begin{equation}
\mathbf{w}^{\mathrm{text}}_{t,c}
=\mathcal{N}\!\left(
\frac{1}{5}\sum_{g=1}^{5}
\mathcal{N}\!\left(
f_{\mathrm{text}}(\pi_{t,g}(\operatorname{cls}_{t,c}))
\right)
\right),
\label{eq:zs_proto}
\end{equation}
where $c=1,\ldots,C_t$, $\operatorname{cls}_{t,c}$ is the text string for class
$c$, and $\mathcal{N}(\boldsymbol{\xi})=\boldsymbol{\xi}/\|\boldsymbol{\xi}\|_2$.
These prototypes remain unchanged throughout the task stream and serve as
classifier weights.

The goal is to repeatedly update one shared visual LoRA while keeping its
parameter count and inference graph independent of the stream length. Compact
training memory stores class-level internal summaries in place of old images or
previous model copies.

\subsection{Overall Framework}
\label{sec:overview}

LRM represents prior LoRA behavior by sampled input--output pairs of the
internal residual function
$\mathbf{h}\mapsto\boldsymbol{\delta}_{\ell,\boldsymbol{\theta}}(\mathbf{h})$.
The activation in each pair identifies a domain-relevant internal direction;
the residual records the LoRA correction associated with that context. Their
later mismatch exposes residual drift directly.

\begin{figure*}[t]
\centering
\includegraphics[width=0.8\textwidth]{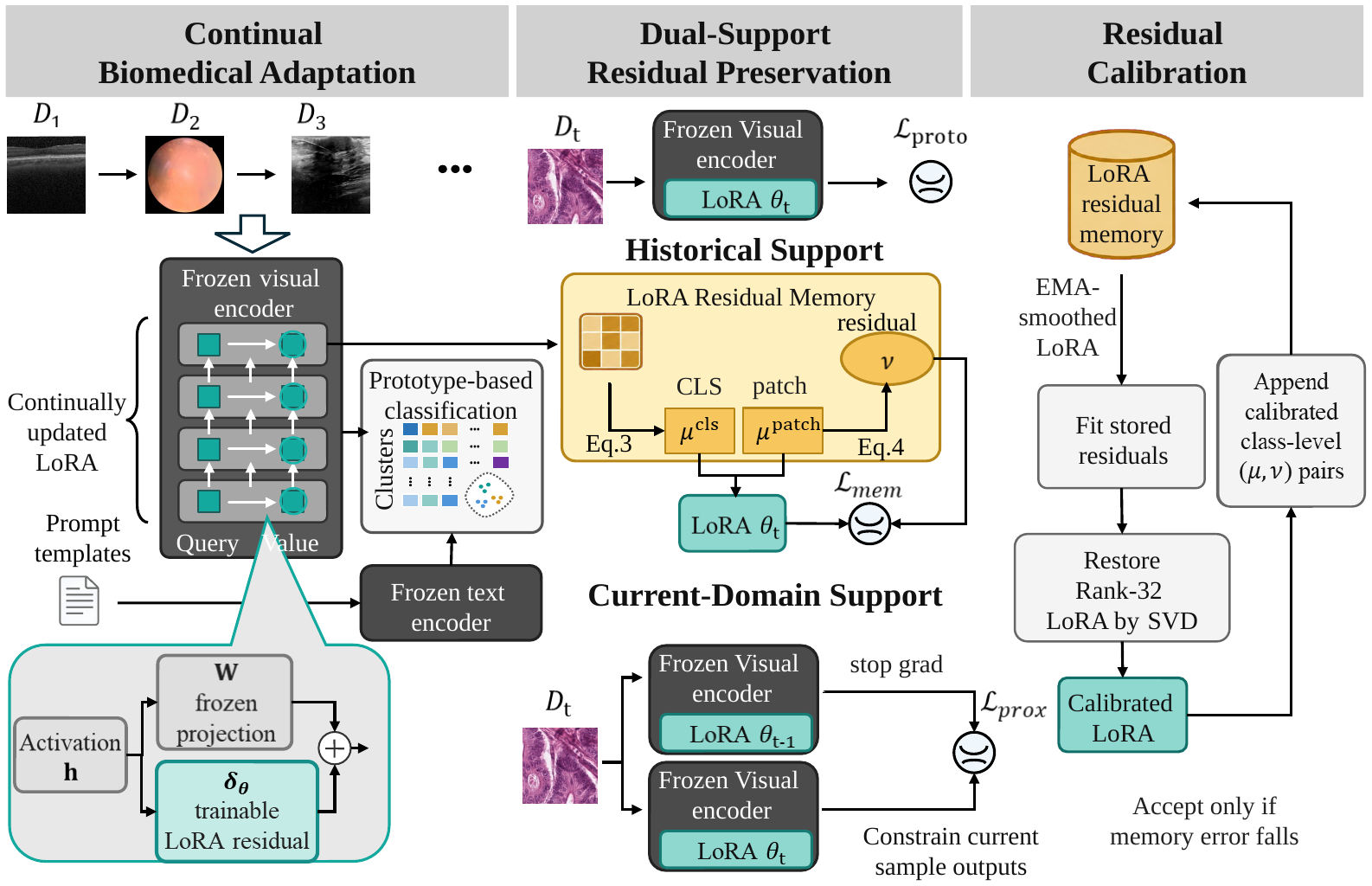}
\caption{LRM training cycle. Persistent pairs
$(\boldsymbol{\mu},\boldsymbol{\nu})$ preserve historical context and its LoRA
correction, while current samples provide prototype supervision and fixed
pre-update outputs. $\mathbf{h}$, $\mathbf{W}$,
$\boldsymbol{\delta}_{\boldsymbol{\theta}}(\mathbf{h})$, and
$\boldsymbol{\theta}_{t-1}/\boldsymbol{\theta}_{t}$ denote a token activation,
frozen projection, LoRA residual, and inherited/updated states.
$\mathcal{L}_{\mathrm{proto}}$, $\mathcal{L}_{\mathrm{mem}}$, and
$\mathcal{L}_{\mathrm{prox}}$ denote prototype supervision, historical
matching, and current-sample stabilization. EMA and Residual Calibration
produce the accepted low-rank map and updated memory.}
\label{fig:lrm_framework}
\end{figure*}

Figure~\ref{fig:lrm_framework} summarizes the repeated four-step cycle. The
inherited model first records normalized pre-update outputs for incoming
samples, while persistent activation--residual pairs provide historical
support. Optimization combines both supports: historical pairs maintain LoRA
residual behavior at representative historical activations, and pre-update
outputs stabilize feature learning on current data. An EMA is maintained
throughout optimization to smooth the LoRA trajectory, after which Residual
Calibration further aligns its residuals with the stored historical values. The resulting
LoRA generates class-level pairs for the new task, which are appended to
persistent memory; the temporary outputs are then discarded. Throughout the
stream, inference uses one shared LoRA and fixed text prototypes with an
unchanged architecture.
Table~\ref{tab:notation} summarizes the notation used throughout the LRM cycle.

\begin{table}[t]
\centering
\footnotesize
\setlength{\tabcolsep}{2.5pt}
\begin{tabular}{@{}>{\raggedright\arraybackslash}p{.30\columnwidth}>{\raggedright\arraybackslash}p{.63\columnwidth}@{}}
\toprule
\textbf{Symbol} & \textbf{Meaning} \\
\midrule
$t,d$ & current and historical task indices \\
$\ell,c$ & adapted block and class indices \\
$m,u$ & token index; token type in $\{\mathrm{cls},\mathrm{patch}\}$ \\
$D_t,\mathcal{X}_t,C_t,y_t$ & task, training set, task class count, and label function \\
$C_{\mathrm{tot}}$ & total classes accumulated in the observed stream \\
$\mathcal{S},p,r,s$ & adapted blocks, token width, LoRA rank, and residual scale \\
$\mathbf{W}_{\ell}^{o}$ & frozen query or value projection, $o\in\{q,v\}$ \\
$\mathbf{A}_{\ell},\mathbf{B}_{\ell}^{o}$ & shared down- and output-specific up-projection factors \\
$\boldsymbol{\theta}_t$ & shared LoRA state during stage $t$ and accepted afterward \\
$\mathbf{h}_{\ell}(x,m)$ & width-$p$ token activation entering block $\ell$ \\
$\boldsymbol{\delta}_{\ell,\boldsymbol{\theta}}$, $\mathbf{G}_{\ell,\boldsymbol{\theta}}$ & joint query/value residual and its linear map \\
$\boldsymbol{\mu}^{u}_{\ell,d,c},\boldsymbol{\nu}^{u}_{\ell,d,c}$ & stored class activation and its historical LoRA residual \\
$\mathcal{B}_{t-1}$ & persistent activation--residual pairs from tasks before $t$ \\
$\mathbf{z}_{\boldsymbol{\theta}},\mathbf{z}^{\mathrm{pre}}_{t,i}$ & normalized visual output and temporary pre-update output \\
$P,N_b,N_{\mathrm{mem}}$ & patch-token, minibatch, and per-block memory sizes \\
$\tau,\lambda_p,\lambda_m$ & softmax temperature and two loss weights \\
$\rho,\gamma,\beta$ & EMA decay, calibration strength, and normalized calibration coefficient \\
$\widetilde{\boldsymbol{\theta}},\mathbf{G}^{\star},\mathbf{G}^{\mathrm{cal}}$ & EMA state, full calibration solution, and accepted rank-$r$ map \\
\bottomrule
\end{tabular}
\caption{Core notation used in the LRM cycle.}
\label{tab:notation}
\end{table}

\paragraph{Shared visual LoRA.}

LRM inserts coupled query/value LoRA~\cite{hu2022lora} into each adapted visual
block $\ell\in\mathcal{S}$, where $\mathcal{S}$ is the set of adapted blocks.
The token width is $p$, the LoRA bottleneck rank is $r$, and $s$ is the fixed
residual scale. For token activation
$\mathbf{h}\in\mathbb{R}^{p}$, shared down-projection
$\mathbf{A}_{\ell}\in\mathbb{R}^{r\times p}$ forms the bottleneck, and
$\mathbf{B}^{q}_{\ell},\mathbf{B}^{v}_{\ell}\in\mathbb{R}^{p\times r}$ produce
the two residuals with fixed scale $s$:
\begin{equation}
\begin{aligned}
\boldsymbol{\delta}^{o}_{\ell,\boldsymbol{\theta}}(\mathbf{h})
&=s\mathbf{B}^{o}_{\ell}\mathbf{A}_{\ell}\mathbf{h},
\quad o\in\{q,v\},\\
\boldsymbol{\delta}_{\ell,\boldsymbol{\theta}}(\mathbf{h})
&=
\begin{bmatrix}
\boldsymbol{\delta}^{q}_{\ell,\boldsymbol{\theta}}(\mathbf{h})\\
\boldsymbol{\delta}^{v}_{\ell,\boldsymbol{\theta}}(\mathbf{h})
\end{bmatrix}
\equiv \mathbf{G}_{\ell,\boldsymbol{\theta}}\mathbf{h}
\in\mathbb{R}^{2p}.
\end{aligned}
\label{eq:lora_residual}
\end{equation}
Here
$\mathbf{G}_{\ell,\boldsymbol{\theta}}=s[(\mathbf{B}^{q}_{\ell})^{\top},
(\mathbf{B}^{v}_{\ell})^{\top}]^{\top}\mathbf{A}_{\ell}$ is the joint residual
map. Each $\boldsymbol{\delta}^{o}$ is added to frozen projection
$\mathbf{W}_{\ell}^{o}\mathbf{h}$; the key projection and backbone also remain
frozen. The trainable state is
$\boldsymbol{\theta}=\{\mathbf{A}_{\ell},\mathbf{B}^{q}_{\ell},
\mathbf{B}^{v}_{\ell}\}_{\ell\in\mathcal{S}}$. State
$\boldsymbol{\theta}_t$ is initialized from $\boldsymbol{\theta}_{t-1}$ and
updated on $D_t$, while $\boldsymbol{\theta}_d$ denotes the accepted state
after $D_d$. Here $f_{\mathrm{vis},\boldsymbol{\theta}}$ denotes the complete
visual encoder formed by the frozen backbone and LoRA state
$\boldsymbol{\theta}$. Its normalized output is
$\mathbf{z}_{\boldsymbol{\theta}}(x)=\mathcal{N}(f_{\mathrm{vis},\boldsymbol{\theta}}(x))$.

Because the base query and value projection weights remain frozen, matching
LoRA residuals at a stored activation is exactly equivalent to matching the
corresponding adapted projection outputs.

\subsection{Recording Historical LoRA Behavior}

After learning task $d$ on $D_d$, LRM constructs these pairs for each class at
every adapted block. Let
$\mathcal{X}_{d,c}=\{x\in\mathcal{X}_d:y_d(x)=c\}$ be the training images of
class $c$ in task $d$. For image $x$, let
$\mathbf{h}_{\ell}(x,m)\in\mathbb{R}^{p}$ denote the activation of token $m$
entering the query and value projections of block $\ell$. Index $m=0$ denotes
the CLS token, and $m\in\{1,\ldots,P\}$ denotes one of the $P$ patch tokens. The
representative CLS and patch activations are
\begin{equation}
\begin{aligned}
\boldsymbol{\mu}^{\mathrm{cls}}_{\ell,d,c}
&=\frac{1}{|\mathcal{X}_{d,c}|}
\sum_{x\in\mathcal{X}_{d,c}}\mathbf{h}_{\ell}(x,0),\\
\boldsymbol{\mu}^{\mathrm{patch}}_{\ell,d,c}
&=\frac{1}{|\mathcal{X}_{d,c}|}
\sum_{x\in\mathcal{X}_{d,c}}
\frac{1}{P}\sum_{m=1}^{P}\mathbf{h}_{\ell}(x,m).
\end{aligned}
\label{eq:activation_anchors}
\end{equation}
The two representatives provide global and aggregated patch-token views with
storage independent of the number of class images.
For $u\in\{\mathrm{cls},\mathrm{patch}\}$, LRM evaluates the concatenated query and value residual at each representative activation. Here,
$\operatorname{stopgrad}[\cdot]$ stores its argument as a fixed target without
propagating gradients through its construction:
\begin{equation}
\boldsymbol{\nu}_{\ell,d,c}^{u}
=\operatorname{stopgrad}\!\left[
\boldsymbol{\delta}_{\ell,\boldsymbol{\theta}_d}
\left(\boldsymbol{\mu}_{\ell,d,c}^{u}\right)
\right].
\label{eq:anchor_residual}
\end{equation}
Before stage $t$, the persistent memory is
$\mathcal{B}_{t-1}=\{(\boldsymbol{\mu}_{\ell,d,c}^{u},
\boldsymbol{\nu}_{\ell,d,c}^{u}):\ell\in\mathcal{S},d<t,c\leq C_d,
u\in\{\mathrm{cls},\mathrm{patch}\}\}$. It stores class-level internal
summaries in place of source images and historical model parameters.

\subsection{Preserving Historical and Current Supports}

The two supports address complementary parts of a sequential update.
Historical pairs expose activation directions absent from $D_t$, while
pre-update outputs stabilize the inherited representation on $D_t$. LRM
constrains both supports while prototype supervision supplies the plasticity
required for the new labels.

For the historical support, LRM evaluates the current LoRA at every stored
activation and penalizes deviation from its paired historical residual. The
implementation gives every previous task and adapted block equal weight:
\begin{equation}
\begin{aligned}
\mathcal{L}_{\mathrm{mem}}
&=\frac{1}{|\mathcal{S}|(t-1)}
\sum_{\ell\in\mathcal{S}}\sum_{d<t}\mathcal{E}_{\ell,d},\\
\mathcal{E}_{\ell,d}
&=\frac{1}{2C_d}\sum_{c=1}^{C_d}
\sum_{u\in\{\mathrm{cls},\mathrm{patch}\}}
\left\|
\boldsymbol{\delta}_{\ell,\boldsymbol{\theta}_t}
\left(\boldsymbol{\mu}_{\ell,d,c}^{u}\right)
-\boldsymbol{\nu}_{\ell,d,c}^{u}
\right\|_2^2 .
\end{aligned}
\label{eq:residual_memory}
\end{equation}
Here, $\mathcal{E}_{\ell,d}$ is the mean residual error for block $\ell$ and
previous task $d$. Averaging across tasks and blocks prevents tasks with more
classes from dominating solely because they contribute more entries.
Equation~\ref{eq:residual_memory} makes the function-space distinction
operational: the loss penalizes evaluations of the composed residual map
$\mathbf{G}_{\ell,\boldsymbol{\theta}_t}\boldsymbol{\mu}$, rather than LoRA
factor displacement or membership in a prescribed update subspace.

For the current support, the inherited model evaluates each available sample
before optimization on $D_t$. The complete visual encoder combines the frozen
backbone with $\boldsymbol{\theta}_{t-1}$ and records
\begin{equation}
\mathbf{z}^{\mathrm{pre}}_{t,i}
=\operatorname{stopgrad}\!\left[
\mathbf{z}_{\boldsymbol{\theta}_{t-1}}(x_i)
\right],
\qquad x_i\in\mathcal{X}_t .
\label{eq:prox_target}
\end{equation}
This operation keeps the pre-update reference fixed during optimization on
$D_t$.
For a minibatch of size $N_b$, the current output is constrained by
\begin{equation}
\mathcal{L}_{\mathrm{prox}}
=\frac{1}{N_b}\sum_{i=1}^{N_b}
\left\|
\mathbf{z}_{\boldsymbol{\theta}_t}(x_i)-\mathbf{z}^{\mathrm{pre}}_{t,i}
\right\|_2^2 .
\label{eq:prox}
\end{equation}
The pre-update outputs are discarded after training $D_t$.

Supervised adaptation to the incoming task is driven by the prototype
classification loss:
\begin{equation}
\begin{aligned}
\operatorname{logit}_{i,c}
&=\mathbf{z}_{\boldsymbol{\theta}_t}(x_i)^\top
\mathbf{w}^{\mathrm{text}}_{t,c}/\tau,\\
\mathcal{L}_{\mathrm{proto}}
&=-\frac{1}{N_b}\sum_{i=1}^{N_b}
\log
\frac{\exp(\operatorname{logit}_{i,y_t(x_i)})}
 {\sum_{c=1}^{C_t}\exp(\operatorname{logit}_{i,c})},
\end{aligned}
\label{eq:prototype_ce}
\end{equation}
where $\tau>0$ is the prototype-softmax temperature.

The complete LRM objective is
\begin{equation}
\mathcal{L}
=\mathcal{L}_{\mathrm{proto}}
+\lambda_p\mathcal{L}_{\mathrm{prox}}
+\lambda_m\mathcal{L}_{\mathrm{mem}}.
\label{eq:objective}
\end{equation}
The objective uses $\tau=0.01$, $\lambda_p=2$, and $\lambda_m=0.25$. The
implementation activates current-sample support only for $t>1$ and historical
support only when $\mathcal{B}_{t-1}$ is nonempty; both losses are therefore
zero at task 1.

\subsection{Residual Calibration and Memory Update}

During task optimization, an exponential moving average (EMA) reduces
last-step variation. After step $k$,
\begin{equation}
\widetilde{\boldsymbol{\theta}}^{(k)}
=\rho\widetilde{\boldsymbol{\theta}}^{(k-1)}
+(1-\rho)\boldsymbol{\theta}^{(k)},
\end{equation}
where $\widetilde{\boldsymbol{\theta}}^{(0)}=\boldsymbol{\theta}_{t-1}$ and
$\rho=0.9$. After training, the EMA state replaces the last-step state.

For $t>1$, finite low-rank optimization can still leave mismatch on
$\mathcal{B}_{t-1}$. At one block, let
$\widetilde{\mathbf{G}}_{\ell,t}$ be the residual map of the EMA-smoothed
LoRA, and stack stored activations and historical residuals as rows of
$\mathbf{H}_{\ell}\in\mathbb{R}^{N_{\mathrm{mem}}\times p}$ and
$\mathbf{V}_{\ell}\in\mathbb{R}^{N_{\mathrm{mem}}\times 2p}$, respectively.
With $\beta=\gamma/N_{\mathrm{mem}}$, Residual Calibration solves
\begin{equation}
\begin{aligned}
\min_{\mathbf{G}}\;&
\|\mathbf{G}-\widetilde{\mathbf{G}}_{\ell,t}\|_F^2
+\beta\|\mathbf{H}_{\ell}\mathbf{G}^{\top}-\mathbf{V}_{\ell}\|_F^2,\\
\mathbf{G}_{\ell,t}^{\star\top}
=\;&(\mathbf{I}+\beta\mathbf{H}_{\ell}^{\top}\mathbf{H}_{\ell})^{-1}
(\widetilde{\mathbf{G}}_{\ell,t}^{\top}
+\beta\mathbf{H}_{\ell}^{\top}\mathbf{V}_{\ell}),
\end{aligned}
\label{eq:calibration_closed_form}
\end{equation}
where $N_{\mathrm{mem}}$ is the number of pairs at that block,
$\mathbf{I}\in\mathbb{R}^{p\times p}$ is the
identity matrix, $\|\cdot\|_F$ is the Frobenius norm, and $\gamma=0.1$. The first term
keeps the current-task map nearby; the second reduces mismatch with the stored
historical residuals. A rank-$r$ truncated SVD converts
$\mathbf{G}_{\ell,t}^{\star}$ back to LoRA factors. The rank-$r$ map
$\mathbf{G}^{\mathrm{cal}}_{\ell,t}$ is accepted when its mean memory error is
no greater than that of $\widetilde{\mathbf{G}}_{\ell,t}$; otherwise the
EMA-smoothed factors are retained. The accepted $\boldsymbol{\theta}_t$ then
generates the task-$t$ pairs in
Equations~\ref{eq:activation_anchors}--\ref{eq:anchor_residual}, which are
appended to form $\mathcal{B}_t$.

\subsection{Local Projection-Drift Bound}

The stored representatives yield a local characterization of projection
preservation. Let $\mathbf{G}_{\ell,j}:=
\mathbf{G}_{\ell,\boldsymbol{\theta}_j}$ be the joint residual map after task
$j$, and let $\mathbf{W}_{\ell}$ stack the frozen query and value maps.

\begin{proposition}
\label{prop:residual_drift}
For the same historical token evaluated under model states $d$ and $t$, let
$\mathbf{h}_{\ell,d}$ and $\mathbf{h}_{\ell,t}$ be the respective inputs to
block $\ell$. Let $\boldsymbol{\mu}$ be its stored class-level representative
of the same token type and
$\boldsymbol{\nu}=\mathbf{G}_{\ell,d}\boldsymbol{\mu}$. Define
$\mathbf{p}_{\ell,j}=(\mathbf{W}_{\ell}+\mathbf{G}_{\ell,j})
\mathbf{h}_{\ell,j}$,
$\kappa_{\ell,t,d}=\|\mathbf{G}_{\ell,t}\|_2+
\|\mathbf{G}_{\ell,d}\|_2$, and
$\alpha_{\ell,t}=\|\mathbf{W}_{\ell}\|_2+
\|\mathbf{G}_{\ell,t}\|_2$, where the matrix norm is spectral. Then
\begingroup\small
\begin{equation}
\begin{aligned}
\|\mathbf{p}_{\ell,t}-\mathbf{p}_{\ell,d}\|_2
\leq{}&\|\mathbf{G}_{\ell,t}\boldsymbol{\mu}-\boldsymbol{\nu}\|_2\\
&+\kappa_{\ell,t,d}\|\mathbf{h}_{\ell,d}-\boldsymbol{\mu}\|_2
+\alpha_{\ell,t}\|\mathbf{h}_{\ell,t}-\mathbf{h}_{\ell,d}\|_2.
\end{aligned}
\label{eq:compact_residual_bound}
\end{equation}
\endgroup
\end{proposition}

The terms capture stored-point mismatch, representative coverage, and upstream
activation drift, respectively. The last is zero at the first adapted block
but may persist later. The bound characterizes local Q/V projection drift;
derivations and a conditional comparison appear in the supplement.

\section{Experiments}
\label{sec:experiments}

The experiments evaluate final accuracy and retention across two visual
backbones, multiple stream lengths, and five task orders.

\begin{table*}[!t]
\centering
\small
\setlength{\tabcolsep}{4.0pt}
\begin{tabular}{@{}lcccccc@{}}
\toprule
\textbf{Method} & \textbf{Year} & \textbf{Resident} & \textbf{Persist.} & \textbf{Final Avg.} & \textbf{Avg. BWT} & \textbf{Forgetting} \\
\midrule
Frozen & -- & 0 & 0 & $24.06\pm0.07$ & $0.00\pm0.00$ & $0.00\pm0.00$ \\
Unconstrained & -- & 0.295M & 0 & $52.19\pm3.19$ & $-32.79\pm3.73$ & $32.93\pm3.82$ \\
Offline Joint & -- & 0.295M & 0 & $80.12\pm0.41$ & -- & -- \\
\addlinespace[2pt]
EWC & 2017 & 0.295M & 18.00 MiB & $63.06\pm5.31$ & $-19.88\pm5.69$ & $20.19\pm5.70$ \\
LwF & 2017 & 0.295M & 1.12 MiB & $68.67\pm2.30$ & $-13.80\pm2.72$ & $14.14\pm2.79$ \\
Pooled latent replay & -- & 0.295M & 1.55 MiB & $71.05\pm1.43$ & $-11.35\pm1.68$ & $11.75\pm1.82$ \\
InfLoRA & 2024 & 2.212M & 7.82 MiB & $75.94\pm1.67$ & $-3.65\pm1.20$ & $3.95\pm1.15$ \\
PLAN & 2025 & 4.719M & 24 KiB & $61.47\pm2.09$ & $-20.16\pm2.55$ & $20.32\pm2.61$ \\
EWC-LoRA & 2026 & 1.659M & 54.00 MiB & $54.52\pm6.79$ & $-3.90\pm1.36$ & $4.60\pm1.00$ \\
KeepLoRA & 2026 & 0 & 17.28 MiB & $76.55\pm0.47$ & $-3.14\pm1.09$ & $3.67\pm0.97$ \\
DualLoRA & 2026 & 0.553M & 62.62 MiB & $75.18\pm0.88$ & $-3.41\pm0.17$ & $3.80\pm0.19$ \\
\addlinespace[2pt]
\textbf{LRM} & Ours & 0.295M & 1.58 MiB & $\mathbf{78.62\pm0.80}$ & $\mathbf{-2.81\pm0.52}$ & $\mathbf{3.20\pm0.62}$ \\
\bottomrule
\end{tabular}
\caption{Eight-task QuiltNet-B/32 results (\%; mean $\pm$ sample SD over five
order means). Resident/Persist.: inference-time parameters/between-task state.
Bold marks the best continual method.}
\label{tab:main}
\end{table*}

\subsection{Setup}

The first seven tasks use the official $224\times224$ MedMNIST+
partitions~\cite{yang2023medmnist}; the final task uses the official slide-disjoint
PatchCamelyon partitions~\cite{veeling2018rotation}, adding a cross-source
shift beyond a single benchmark suite. Deterministic class-stratified sampling
caps each partition at 2,000 images. The task order is OCTMNIST, RetinaMNIST,
BreastMNIST, BloodMNIST, PathMNIST, DermaMNIST, TissueMNIST, and
PatchCamelyon; the five- and seven-task settings use its corresponding
prefixes. Order robustness uses five permutations on both backbones, including
PCam-first and PCam-midstream orders, with hyperparameters fixed across orders.

The main comparison uses QuiltNet-B/32~\cite{ikezogwo2023quilt}; the backbone
comparison evaluates the same stream on
BiomedCLIP~\cite{zhang2023biomedclip}. The comparisons include InfLoRA, PLAN,
EWC-LoRA, KeepLoRA, and DualLoRA, together with EWC, LwF, pooled latent replay,
Frozen, and Offline Joint controls. LRM hyperparameters are selected separately
by mean validation accuracy on each backbone; both select the same pair before
test evaluation. Within each
backbone, all rows share the checkpoint, audited partitions, class strings,
preprocessing, and paired seeds, without augmentation or early stopping. LRM
and the basic controls use
rank-32 Q/V LoRA in the final four blocks and the same fixed five-template
classifier. Recent methods retain their defining adaptation structures.

LRM adapts the final four visual blocks with token width $p=768$, rank $r=32$,
and residual scale $s=1$, yielding $4(3pr)=294{,}912$ trainable parameters.
Each class contributes two FP16 activation representatives and two FP16 LoRA
residuals per adapted layer. Across four layers and 45 classes, persistent memory is
$2\cdot4\cdot45\cdot(768+1536)\cdot2=1{,}658{,}880$ bytes, or 1.58 MiB.
For $C_{\mathrm{tot}}$ accumulated classes and $b$ bytes per scalar, persistent
memory is $6|\mathcal{S}|C_{\mathrm{tot}}pb$ bytes, while the
$3|\mathcal{S}|pr$ resident LoRA parameters are independent of stream length.

\paragraph{Metrics and uncertainty.}
For a $T$-task stream, let $A_{t,d}=\operatorname{Acc}^{(t)}(D_d)$ denote
accuracy on task $d$ after stage $t$. We report final average accuracy as the
primary metric, average backward transfer (BWT), and average forgetting (AF):
\begin{equation}
\begin{aligned}
\operatorname{AvgAcc}
&=\frac{1}{T}\sum_{d=1}^{T}A_{T,d},\\
\operatorname{BWT}
&=\frac{1}{T-1}\sum_{d=1}^{T-1}
\left(A_{T,d}-A_{d,d}\right),\\
\operatorname{AF}
&=\frac{1}{T-1}\sum_{d=1}^{T-1}
\left(\max_{d\leq q<T}A_{q,d}-A_{T,d}\right).
\end{aligned}
\label{eq:continual_metrics}
\end{equation}
Unless stated otherwise, tables report mean and sample standard deviation over
paired seeds 42--46. Tables~\ref{tab:main} and~\ref{tab:prefix_scaling}
instead summarize five task orders, each evaluated with these seeds. Both
ViT-B biomedical VLMs use one continually updated shared LoRA under supervised
task-aware adaptation with known classes.

\begin{center}
\begin{minipage}{\columnwidth}
\centering
\small
\setlength{\tabcolsep}{1.0pt}
\begin{tabular*}{\columnwidth}{@{\extracolsep{\fill}}lcccccc@{}}
\toprule
\textbf{No.} & \textbf{Dataset} & \textbf{Modality} & \textbf{Cls.} &
\textbf{Train} & \shortstack{\textbf{Val.}} & \textbf{Test} \\
\midrule
1 & OCT & OCT & 4 & 2,000 & 2,000 & 975 \\
2 & Retina & Fundus & 5 & 1,075 & 120 & 400 \\
3 & Breast & Ultrasound & 2 & 542 & 78 & 156 \\
4 & Blood & Microscopy & 8 & 2,000 & 1,711 & 2,000 \\
5 & Path & Histopathology & 9 & 2,000 & 2,000 & 2,000 \\
\midrule
6 & Derma & Dermoscopy & 7 & 2,000 & 1,002 & 2,000 \\
7 & Tissue & Microscopy & 8 & 2,000 & 2,000 & 2,000 \\
\midrule
8 & PCam & Histopathology & 2 & 2,000 & 2,000 & 2,000 \\
\bottomrule
\end{tabular*}
\captionof{table}{Dataset order and retained partition sizes.}
\label{tab:domains}
\end{minipage}
\end{center}

\subsection{Main Comparison}

Table~\ref{tab:main} compares LRM with the reference controls and continual
methods across five orders of the eight-task QuiltNet stream. Resident denotes
additional adaptation parameters required at inference; persistent denotes
auxiliary state carried between training stages. Optimizer state and
current-task buffers are transient and excluded. LwF's 1.12 MiB is one frozen
FP32 copy of the immediately preceding 0.295M-parameter LoRA teacher, replaced
after each stage. LRM retains one 0.295M-parameter LoRA and 1.58 MiB of
persistent memory. Its resident parameter count is lower
than InfLoRA (2.212M), PLAN (4.719M), EWC-LoRA (1.659M), and DualLoRA
(0.553M). KeepLoRA has no resident parameters but retains 17.28 MiB of
persistent state.

Offline Joint is a fixed-capacity pooled-data reference. It trains the same
rank-32 Q/V LoRA and classifier on the union of all eight training sets with
task-balanced domain sampling. With access to all task data simultaneously,
the tuned joint reference reaches $80.12\pm0.41\%$ across the five orders.

With this compact adaptation state, LRM obtains the highest final average
accuracy among the continual methods, reaching $78.62\pm0.80\%$ across task
orders. It exceeds InfLoRA by 2.68 points, KeepLoRA by 2.07 points, and
DualLoRA by 3.44 points, while also obtaining the highest average BWT and
lowest forgetting. Its 0.80-point order standard deviation is lower than that
of every learned continual method except KeepLoRA.

LRM also ranks first among continual methods in each of the five QuiltNet orders. In the Reverse and
PCam-first orders, both of which place PCam first, it reaches $78.46\%$ and
$77.68\%$, respectively.

\begin{figure}[!ht]
\centering
\includegraphics[width=0.8\columnwidth]{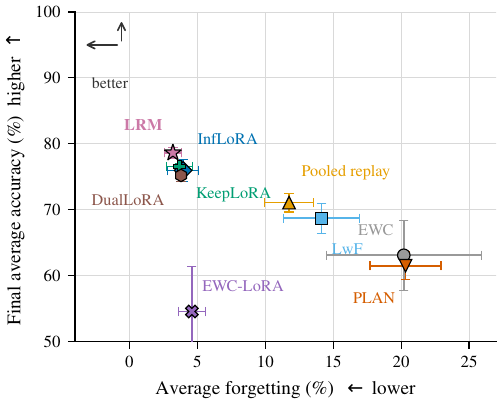}
\caption{Accuracy--forgetting tradeoff for the continual methods in
Table~\ref{tab:main}. Markers and error bars show mean $\pm$ sample standard
deviation across the five order-level means on both axes.
Lower average forgetting and higher final average accuracy are preferred.}
\label{fig:tradeoff}
\end{figure}

\subsection{Results Across Backbones and Stream Stages}

Table~\ref{tab:main} uses QuiltNet-B/32 on five complete eight-task sequences.
Table~\ref{tab:prefix_scaling} reports BiomedCLIP accuracy after stages five,
seven, and eight of five complete task orders. Because the tasks encountered by
stages five and seven vary across orders, these results compare performance at
matched stream positions rather than on fixed task subsets.

\begin{table}[t]
\centering
\small
\setlength{\tabcolsep}{1.0pt}
\begin{tabular}{@{}lcccc@{}}
\toprule
\textbf{Method} & \textbf{5 tasks} & \textbf{7 tasks} & \textbf{8 tasks} & \textbf{Mean} \\
\midrule
EWC & $74.33\pm4.29$ & $65.36\pm6.43$ & $63.26\pm5.77$ & $67.65$ \\
LwF & $\underline{80.62\pm1.19}$ & $77.32\pm2.28$ & $74.59\pm1.00$ & $77.51$ \\
InfLoRA & $80.02\pm1.50$ & $\underline{77.56\pm2.02}$ & $74.68\pm0.59$ & $77.42$ \\
PLAN & $78.84\pm2.46$ & $75.04\pm1.56$ & $72.00\pm1.46$ & $75.29$ \\
EWC-LoRA & $79.66\pm2.99$ & $74.27\pm2.95$ & $71.53\pm2.05$ & $75.15$ \\
KeepLoRA & $79.86\pm2.30$ & $77.45\pm2.00$ & $\underline{75.88\pm0.51}$ & $\underline{77.73}$ \\
DualLoRA & $79.59\pm2.82$ & $75.49\pm2.30$ & $72.85\pm1.32$ & $75.98$ \\
\textbf{LRM} & $\mathbf{81.48\pm2.36}$ & $\mathbf{78.21\pm2.42}$ & $\mathbf{75.96\pm0.72}$ & $\mathbf{78.55}$ \\
\bottomrule
\end{tabular}
\caption{BiomedCLIP accuracy after the first 5, first 7, and all 8 tasks (\%;
mean $\pm$ sample SD over five order means). Mean averages stages;
bold/underline mark the best/second-best.}
\label{tab:prefix_scaling}
\end{table}

LRM ranks first among the continual methods on both backbones for the complete
eight-task stream, reaching $78.62\pm0.80\%$ across QuiltNet-B/32 task orders and
$75.96\pm0.72\%$ across BiomedCLIP task orders. Across the three evaluated
BiomedCLIP stages, LRM obtains the highest average accuracy of $78.55\%$.

\subsection{Ablation Study}
\label{sec:ablation}

Table~\ref{tab:ablation} isolates historical support (H), current support (C),
EMA, and Residual Calibration. The first four rows form a $2\times2$ support
design with EMA enabled and calibration disabled.

\begin{table}[t]
\centering
\small
\setlength{\tabcolsep}{1pt}
\resizebox{\columnwidth}{!}{%
\begin{tabular}{@{}lcccccccc@{}}
\toprule
\textbf{Variant} & \textbf{H} & \textbf{C} & \textbf{EMA} &
\textbf{Cal.} & \textbf{5 tasks} & \textbf{7 tasks} & \textbf{8 tasks} & \textbf{Mean} \\
\midrule
None & -- & -- & $\checkmark$ & -- & $76.57\pm4.58$ & $69.90\pm3.92$ & $63.78\pm1.14$ & $70.08$ \\
Current & -- & $\checkmark$ & $\checkmark$ & -- & $79.75\pm2.75$ & $73.73\pm3.42$ & $69.93\pm1.63$ & $74.47$ \\
Historical & $\checkmark$ & -- & $\checkmark$ & -- & $80.02\pm3.06$ & $75.99\pm2.08$ & $73.27\pm0.68$ & $76.43$ \\
Dual & $\checkmark$ & $\checkmark$ & $\checkmark$ & -- & $81.10\pm2.35$ & $77.75\pm2.24$ & $75.14\pm0.90$ & $78.00$ \\
No EMA & $\checkmark$ & $\checkmark$ & -- & $\checkmark$ & $81.11\pm2.27$ & $77.85\pm2.33$ & $75.64\pm0.95$ & $78.20$ \\
\textbf{Full LRM} & $\checkmark$ & $\checkmark$ & $\checkmark$ & $\checkmark$ &
$\mathbf{81.48\pm2.36}$ & $\mathbf{78.21\pm2.42}$ & $\mathbf{75.96\pm0.72}$ & $\mathbf{78.55}$ \\
\bottomrule
\end{tabular}
}
\caption{BiomedCLIP ablation after the first 5, first 7, and all 8 tasks (\%;
mean $\pm$ sample SD over five order means). Mean averages stages; H/C:
historical/current support; Cal.: Residual Calibration. Bold marks the best.}
\label{tab:ablation}
\end{table}

Relative to None, current support raises accuracy by 3.18, 3.83, and 6.15
points after 5, 7, and 8 tasks, respectively; historical support raises it by
3.45, 6.09, and 9.49 points. Dual support exceeds the stronger single-support
cell by 1.08, 1.76, and 1.87 points across the same stages. Residual
Calibration raises the corresponding descriptive means by 0.38, 0.46, and
0.82 points. Full LRM has the highest mean at every stage and the highest
average across stages.

\subsection{Mechanism Analysis}
\label{sec:mechanism_analysis}

Stagewise retention and post-hoc residual diagnostics examine how LRM changes
the adaptation dynamics beyond the final aggregate metrics.

\begin{figure}[t]
\centering
\includegraphics[width=\columnwidth]{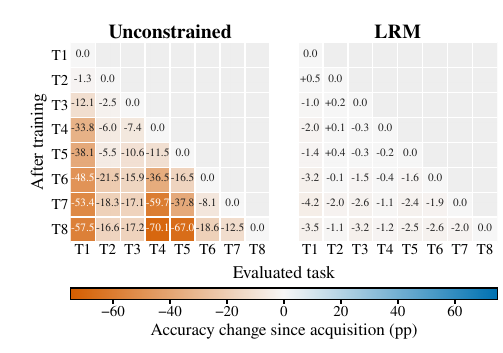}
\caption{Stagewise accuracy change on the eight-task QuiltNet-B/32 stream for
Unconstrained adaptation and LRM, in percentage points. Blue and orange denote
improvement and forgetting; gray denotes tasks not yet observed. $T1$--$T8$
follow the canonical dataset order.}
\label{fig:stagewise_stability}
\end{figure}

Figure~\ref{fig:stagewise_stability} shows the retention pattern behind the
aggregate results. At the final stage, Unconstrained loses 12.5--70.1 points
across the first seven tasks, whereas LRM limits the corresponding reductions
to 1.1--3.5 points.

The post-hoc association analysis uses 140 historical-task/later-stage
observations from the eight-task QuiltNet-B/32 runs and a held-out diagnostic
activation set after model selection and training. Residual
drift correlates with forgetting, with Pearson $r_{\mathrm{P}}=.67$ and a
seed-cluster bootstrap 95\% interval of $[.46,.81]$.

\FloatBarrier
\section{Conclusion}

This work introduced LoRA Residual Memory for continual biomedical
vision--language adaptation without old-image replay. LRM records class-level
activation--residual pairs to preserve the internal corrections learned by one
shared visual LoRA. Historical pairs constrain residual drift, temporary
pre-update outputs stabilize current-task learning, and EMA with Residual
Calibration reduces remaining mismatch. LRM achieves the highest mean final
accuracy among continual methods in all five QuiltNet task orders and the
highest average across the tested BiomedCLIP stream stages. It uses
one fixed-size LoRA and a task-independent inference graph, with compact memory
growing over historical classes and protected layers. Class-incremental,
unlabeled, cross-hospital, and privacy-characterized adaptation remain future
work.

\bibliography{references}

\begin{thebibliography}{28}
\providecommand{\natexlab}[1]{#1}

\bibitem[{Ayromlou et~al.(2024)Ayromlou, Tsang, Abolmaesumi, and Li}]{ccsi2024}
Ayromlou, S.; Tsang, T.; Abolmaesumi, P.; and Li, X. 2024.
\newblock {CCSI}: Continual Class-Specific Impression for Data-Free Class Incremental Learning.
\newblock \emph{Medical Image Analysis}, 97: 103239.

\bibitem[{Bayasi, Hamarneh, and Garbi(2024)}]{gc2tmi2024}
Bayasi, N.; Hamarneh, G.; and Garbi, R. 2024.
\newblock {GC2}: Generalizable Continual Classification of Medical Images.
\newblock \emph{IEEE Transactions on Medical Imaging}, 43(11): 3767--3779.

\bibitem[{Chen et~al.(2026)Chen, Li, Zhuang, Chen, and Lyu}]{chen2026duallora}
Chen, H.; Li, J.; Zhuang, W.; Chen, C.; and Lyu, L. 2026.
\newblock Replay-Free Continual Low-Rank Adaptation with Dynamic Memory.
\newblock In \emph{Proceedings of the IEEE/CVF Conference on Computer Vision and Pattern Recognition (CVPR) Workshops}, 3161--3170.

\bibitem[{Daniel et~al.(2026)Daniel, Verdelho, Barata, and Santiago}]{rbaca2025}
Daniel, R.; Verdelho, M.~R.; Barata, C.; and Santiago, C. 2026.
\newblock Continual Deep Active Learning for Medical Imaging: Replay-Based Architecture for Context Adaptation.
\newblock In \emph{Pattern Recognition and Image Analysis: 12th Iberian Conference, IbPRIA 2025}, volume 15938 of \emph{Lecture Notes in Computer Science}, 108--121. Springer Nature Switzerland.

\bibitem[{He, Duan, and Zhu(2025)}]{he2025cllora}
He, J.; Duan, Z.; and Zhu, F. 2025.
\newblock {CL-LoRA}: Continual Low-Rank Adaptation for Rehearsal-Free Class-Incremental Learning.
\newblock In \emph{Proceedings of the IEEE/CVF Conference on Computer Vision and Pattern Recognition (CVPR)}, 30534--30544.

\bibitem[{Hu et~al.(2022)Hu, Shen, Wallis, Allen-Zhu, Li, Wang, Wang, and Chen}]{hu2022lora}
Hu, E.~J.; Shen, Y.; Wallis, P.; Allen-Zhu, Z.; Li, Y.; Wang, S.; Wang, L.; and Chen, W. 2022.
\newblock {LoRA}: Low-Rank Adaptation of Large Language Models.
\newblock In \emph{The Tenth International Conference on Learning Representations}.

\bibitem[{Huang et~al.(2025)Huang, Cao, Lu, Meng, Yang, and Liu}]{huang2025mind}
Huang, L.; Cao, X.; Lu, H.; Meng, Y.; Yang, F.; and Liu, X. 2025.
\newblock Mind the Gap: Preserving and Compensating for the Modality Gap in {CLIP}-Based Continual Learning.
\newblock In \emph{Proceedings of the IEEE/CVF International Conference on Computer Vision (ICCV)}, 3777--3786.

\bibitem[{Ikezogwo et~al.(2023)Ikezogwo, Seyfioglu, Ghezloo, Geva, Mohammed, Anand, Krishna, and Shapiro}]{ikezogwo2023quilt}
Ikezogwo, W.; Seyfioglu, S.; Ghezloo, F.; Geva, D.; Mohammed, F.~S.; Anand, P.~K.; Krishna, R.; and Shapiro, L.~G. 2023.
\newblock {Quilt-1M}: One Million Image--Text Pairs for Histopathology.
\newblock In \emph{Advances in Neural Information Processing Systems (NeurIPS), Datasets and Benchmarks Track}, volume~36.

\bibitem[{Jha, Gong, and Yao(2024)}]{jha2024clap}
Jha, S.; Gong, D.; and Yao, L. 2024.
\newblock {CLAP4CLIP}: Continual Learning with Probabilistic Finetuning for Vision-Language Models.
\newblock In \emph{Advances in Neural Information Processing Systems (NeurIPS)}, volume~37.

\bibitem[{Kirkpatrick et~al.(2017)Kirkpatrick, Pascanu, Rabinowitz, Veness, Desjardins, Rusu, Milan, Quan, Ramalho, Grabska-Barwinska, Hassabis, Clopath, Kumaran, and Hadsell}]{kirkpatrick2017overcoming}
Kirkpatrick, J.; Pascanu, R.; Rabinowitz, N.; Veness, J.; Desjardins, G.; Rusu, A.~A.; Milan, K.; Quan, J.; Ramalho, T.; Grabska-Barwinska, A.; Hassabis, D.; Clopath, C.; Kumaran, D.; and Hadsell, R. 2017.
\newblock Overcoming Catastrophic Forgetting in Neural Networks.
\newblock \emph{Proceedings of the National Academy of Sciences}, 114(13): 3521--3526.

\bibitem[{Li and Hoiem(2018)}]{li2017learning}
Li, Z.; and Hoiem, D. 2018.
\newblock Learning without Forgetting.
\newblock \emph{IEEE Transactions on Pattern Analysis and Machine Intelligence}, 40(12): 2935--2947.

\bibitem[{Liang and Li(2024)}]{liang2024inflora}
Liang, Y.-S.; and Li, W.-J. 2024.
\newblock {InfLoRA}: Interference-Free Low-Rank Adaptation for Continual Learning.
\newblock In \emph{Proceedings of the IEEE/CVF Conference on Computer Vision and Pattern Recognition (CVPR)}, 23638--23647.

\bibitem[{Luo et~al.(2026)Luo, Zhou, Zhang, Wan, Zhang, and Wei}]{luo2026keeplora}
Luo, M.-L.; Zhou, Z.-H.; Zhang, Y.-L.; Wan, Y.; Zhang, M.-L.; and Wei, T. 2026.
\newblock {KeepLoRA}: Continual Learning with Residual Gradient Adaptation.
\newblock In \emph{The Fourteenth International Conference on Learning Representations}.

\bibitem[{McCloskey and Cohen(1989)}]{mccloskey1989catastrophic}
McCloskey, M.; and Cohen, N.~J. 1989.
\newblock Catastrophic Interference in Connectionist Networks: The Sequential Learning Problem.
\newblock In Bower, G.~H., ed., \emph{Psychology of Learning and Motivation}, volume~24, 109--165. Academic Press.

\bibitem[{Pan et~al.(2020)Pan, Swaroop, Immer, Eschenhagen, Turner, and Khan}]{pan2020fromp}
Pan, P.; Swaroop, S.; Immer, A.; Eschenhagen, R.; Turner, R.~E.; and Khan, M.~E. 2020.
\newblock Continual Deep Learning by Functional Regularisation of Memorable Past.
\newblock In \emph{Advances in Neural Information Processing Systems (NeurIPS)}, volume~33.

\bibitem[{Radford et~al.(2021)Radford, Kim, Hallacy, Ramesh, Goh, Agarwal, Sastry, Askell, Mishkin, Clark, Krueger, and Sutskever}]{radford2021learning}
Radford, A.; Kim, J.~W.; Hallacy, C.; Ramesh, A.; Goh, G.; Agarwal, S.; Sastry, G.; Askell, A.; Mishkin, P.; Clark, J.; Krueger, G.; and Sutskever, I. 2021.
\newblock Learning Transferable Visual Models from Natural Language Supervision.
\newblock In \emph{Proceedings of the 38th International Conference on Machine Learning}, volume 139 of \emph{Proceedings of Machine Learning Research}, 8748--8763. PMLR.

\bibitem[{Rebuffi et~al.(2017)Rebuffi, Kolesnikov, Sperl, and Lampert}]{rebuffi2017icarl}
Rebuffi, S.-A.; Kolesnikov, A.; Sperl, G.; and Lampert, C.~H. 2017.
\newblock {iCaRL}: Incremental Classifier and Representation Learning.
\newblock In \emph{Proceedings of the IEEE Conference on Computer Vision and Pattern Recognition (CVPR)}, 2001--2010.

\bibitem[{Rusu et~al.(2016)Rusu, Rabinowitz, Desjardins, Soyer, Kirkpatrick, Kavukcuoglu, Pascanu, and Hadsell}]{rusu2016progressive}
Rusu, A.~A.; Rabinowitz, N.~C.; Desjardins, G.; Soyer, H.; Kirkpatrick, J.; Kavukcuoglu, K.; Pascanu, R.; and Hadsell, R. 2016.
\newblock Progressive Neural Networks.
\newblock \emph{arXiv preprint arXiv:1606.04671}.

\bibitem[{Smith et~al.(2023)Smith, Karlinsky, Gutta, Cascante-Bonilla, Kim, Arbelle, Panda, Feris, and Kira}]{smith2023coda}
Smith, J.~S.; Karlinsky, L.; Gutta, V.; Cascante-Bonilla, P.; Kim, D.; Arbelle, A.; Panda, R.; Feris, R.; and Kira, Z. 2023.
\newblock {CODA-Prompt}: Continual Decomposed Attention-Based Prompting for Rehearsal-Free Continual Learning.
\newblock In \emph{Proceedings of the IEEE/CVF Conference on Computer Vision and Pattern Recognition (CVPR)}, 11909--11919.

\bibitem[{Titsias et~al.(2020)Titsias, Schwarz, Matthews, Pascanu, and Teh}]{titsias2020functional}
Titsias, M.~K.; Schwarz, J.; Matthews, A. G. d.~G.; Pascanu, R.; and Teh, Y.~W. 2020.
\newblock Functional Regularisation for Continual Learning with Gaussian Processes.
\newblock In \emph{The Eighth International Conference on Learning Representations}.

\bibitem[{Veeling et~al.(2018)Veeling, Linmans, Winkens, Cohen, and Welling}]{veeling2018rotation}
Veeling, B.~S.; Linmans, J.; Winkens, J.; Cohen, T.; and Welling, M. 2018.
\newblock Rotation Equivariant {CNNs} for Digital Pathology.
\newblock \emph{arXiv preprint arXiv:1806.03962}.

\bibitem[{Wang, Zhuang, and Zhang(2025)}]{wang2025plan}
Wang, X.; Zhuang, Z.; and Zhang, Y. 2025.
\newblock {PLAN}: Proactive Low-Rank Allocation for Continual Learning.
\newblock In \emph{Proceedings of the IEEE/CVF International Conference on Computer Vision (ICCV)}, 2909--2918.

\bibitem[{Wang, Huang, and Hong(2022)}]{wang2022s}
Wang, Y.; Huang, Z.; and Hong, X. 2022.
\newblock {S-Prompts} Learning with Pre-trained Transformers: An Occam's Razor for Domain Incremental Learning.
\newblock In \emph{Advances in Neural Information Processing Systems (NeurIPS)}, volume~35.

\bibitem[{Wu et~al.(2025)Wu, Xu, Lu, Sun, Liu, Shakil, Ma, Zheng, and Tong}]{crcl2025}
Wu, X.; Xu, Z.; Lu, D.; Sun, J.; Liu, H.; Shakil, S.; Ma, J.; Zheng, Y.; and Tong, R. K.-y. 2025.
\newblock Conservative-Radical Complementary Learning for Class-Incremental Medical Image Analysis with Pre-Trained Foundation Models.
\newblock In \emph{Medical Image Computing and Computer Assisted Intervention (MICCAI 2025)}, volume 15973 of \emph{Lecture Notes in Computer Science}, 56--66. Springer Nature Switzerland.

\bibitem[{Yang et~al.(2023)Yang, Shi, Wei, Liu, Zhao, Ke, Pfister, and Ni}]{yang2023medmnist}
Yang, J.; Shi, R.; Wei, D.; Liu, Z.; Zhao, L.; Ke, B.; Pfister, H.; and Ni, B. 2023.
\newblock {MedMNIST} v2: A Large-Scale Lightweight Benchmark for 2D and 3D Biomedical Image Classification.
\newblock \emph{Scientific Data}, 10(1): 41.

\bibitem[{Yu et~al.(2024)Yu, Zhuge, Zhang, Hu, Wang, Lu, and He}]{yu2024boosting}
Yu, J.; Zhuge, Y.; Zhang, L.; Hu, P.; Wang, D.; Lu, H.; and He, Y. 2024.
\newblock Boosting Continual Learning of Vision-Language Models via Mixture-of-Experts Adapters.
\newblock In \emph{Proceedings of the IEEE/CVF Conference on Computer Vision and Pattern Recognition (CVPR)}, 23219--23230.

\bibitem[{Zhang et~al.(2025)Zhang, Xu, Usuyama, Xu, Bagga, Tinn, Preston, Rao, Wei, Valluri, Wong, Tupini, Wang, Mazzola, Shukla, Liden, Gao, Crabtree, Piening, Bifulco, Lungren, Naumann, Wang, and Poon}]{zhang2023biomedclip}
Zhang, S.; Xu, Y.; Usuyama, N.; Xu, H.; Bagga, J.; Tinn, R.; Preston, S.; Rao, R.; Wei, M.; Valluri, N.; Wong, C.; Tupini, A.; Wang, Y.; Mazzola, M.; Shukla, S.; Liden, L.; Gao, J.; Crabtree, A.; Piening, B.; Bifulco, C.~B.; Lungren, M.~P.; Naumann, T.; Wang, S.; and Poon, H. 2025.
\newblock A Multimodal Biomedical Foundation Model Trained from Fifteen Million Image--Text Pairs.
\newblock \emph{NEJM AI}, 2(1).

\bibitem[{Zheng et~al.(2026)Zheng, Zhang, van~de Weijer, van~de Ven, Du, Zhang, and Tian}]{zheng2026revisiting}
Zheng, Y.; Zhang, Y.; van~de Weijer, J.; van~de Ven, G.~M.; Du, S.; Zhang, X.; and Tian, Z. 2026.
\newblock Revisiting Weight Regularization for Low-Rank Continual Learning.
\newblock In \emph{The Fourteenth International Conference on Learning Representations}.

\end{thebibliography}


\begin{thebibliography}{6}
\providecommand{\natexlab}[1]{#1}

\bibitem[{Chen et~al.(2026)Chen, Li, Zhuang, Chen, and Lyu}]{chen2026duallora}
Chen, H.; Li, J.; Zhuang, W.; Chen, C.; and Lyu, L. 2026.
\newblock Replay-Free Continual Low-Rank Adaptation with Dynamic Memory.
\newblock In \emph{Proceedings of the IEEE/CVF Conference on Computer Vision and Pattern Recognition (CVPR) Workshops}, 3161--3170.

\bibitem[{Luo et~al.(2026)Luo, Zhou, Zhang, Wan, Zhang, and Wei}]{luo2026keeplora}
Luo, M.-L.; Zhou, Z.-H.; Zhang, Y.-L.; Wan, Y.; Zhang, M.-L.; and Wei, T. 2026.
\newblock {KeepLoRA}: Continual Learning with Residual Gradient Adaptation.
\newblock In \emph{The Fourteenth International Conference on Learning Representations}.

\bibitem[{Veeling et~al.(2018)Veeling, Linmans, Winkens, Cohen, and Welling}]{veeling2018rotation}
Veeling, B.~S.; Linmans, J.; Winkens, J.; Cohen, T.; and Welling, M. 2018.
\newblock Rotation Equivariant {CNNs} for Digital Pathology.
\newblock \emph{arXiv preprint arXiv:1806.03962}.

\bibitem[{Wang, Zhuang, and Zhang(2025)}]{wang2025plan}
Wang, X.; Zhuang, Z.; and Zhang, Y. 2025.
\newblock {PLAN}: Proactive Low-Rank Allocation for Continual Learning.
\newblock In \emph{Proceedings of the IEEE/CVF International Conference on Computer Vision (ICCV)}, 2909--2918.

\bibitem[{Yang et~al.(2023)Yang, Shi, Wei, Liu, Zhao, Ke, Pfister, and Ni}]{yang2023medmnist}
Yang, J.; Shi, R.; Wei, D.; Liu, Z.; Zhao, L.; Ke, B.; Pfister, H.; and Ni, B. 2023.
\newblock {MedMNIST} v2: A Large-Scale Lightweight Benchmark for 2D and 3D Biomedical Image Classification.
\newblock \emph{Scientific Data}, 10(1): 41.

\bibitem[{Zheng et~al.(2026)Zheng, Zhang, van~de Weijer, van~de Ven, Du, Zhang, and Tian}]{zheng2026revisiting}
Zheng, Y.; Zhang, Y.; van~de Weijer, J.; van~de Ven, G.~M.; Du, S.; Zhang, X.; and Tian, Z. 2026.
\newblock Revisiting Weight Regularization for Low-Rank Continual Learning.
\newblock In \emph{The Fourteenth International Conference on Learning Representations}.

\end{thebibliography}
\end{document}


\maketitle

\section{Prompt and Label Specification}

Table~\ref{tab:prompt_templates} lists the task-specific template and class
strings used in every experiment. Each class is encoded with this template and
four shared templates: ``a medical image showing \emph{class}.'';
``a biomedical image of \emph{class}.''; ``a clinical image showing
\emph{class}.''; and ``an image of \emph{class}.'' The normalized mean of the
five text embeddings forms the fixed prototype.

\section{Datasets and Evaluation Protocol}

The MedMNIST+ datasets use the official $224\times224$ source
images~\cite{yang2023medmnist}, while PCam uses
PatchCamelyon~\cite{veeling2018rotation}. Each dataset begins from its official training,
validation, and test partitions. PatchCamelyon contributes 2,000
class-balanced images to each retained training, validation, and test split
while preserving its whole-slide partitioning. This independent source broadens the evaluation
beyond the standardized MedMNIST+ collection. No sample is reassigned across
partitions; auditing and deterministic caps only remove samples from their
original split.
The main paper reports the retained count for every partition and task.

Every input image is converted to RGB and normalized with the CLIP image
statistics. MedMNIST+ images retain their $224\times224$ source resolution.
Training, validation, and test splits use at most 2,000 images per task to
bound the internal-token cache. Every cap is a deterministic class-stratified
subsample of the corresponding audited official partition. Before this cap is
applied, cross-partition exact duplicates and high-confidence perceptual matches
are removed from training and validation; the official test partition is not
altered by this duplicate-removal step and is subsequently subject only to the
same deterministic cap. Each resulting cache manifest records the retained sample indices
and audited data fingerprint, binding every run to the same partition contents.
Hyperparameters, including LoRA rank, loss weights, training length, and
baseline regularization strengths, are selected using validation data. Test
partitions are used for final evaluation after model selection. Validation and
test jobs receive separate cache views containing only the split required by
that phase. Each result records its authorized evaluation split, and the
aggregation pipeline verifies this metadata before accepting a run.

For a stream containing $T$ tasks, let $\operatorname{Acc}^{(t)}(D_d)$ denote accuracy on task $d$ after training stage $t$. Final
average accuracy is $T^{-1}\sum_{d=1}^{T}\operatorname{Acc}^{(T)}(D_d)$. Backward transfer for an
earlier task is $\operatorname{Acc}^{(T)}(D_d)-\operatorname{Acc}^{(d)}(D_d)$, and average BWT averages this quantity over
the tasks learned before the final stage. Average forgetting is
\begin{equation}
\operatorname{AF}=\frac{1}{T-1}\sum_{d=1}^{T-1}
\left(\max_{d\leq t<T}\operatorname{Acc}^{(t)}(D_d)
-\operatorname{Acc}^{(T)}(D_d)\right).
\end{equation}
For a fixed task sequence, tables give the mean and sample standard deviation
over seeds 42--46. The five-order tables instead first average these five seeds
within each order and then report the mean and sample standard deviation across
the five order-level means. Thus, seed SD and order-level SD are distinct and
are identified explicitly in each caption.

\begin{table*}[t]
\centering
\small
\setlength{\tabcolsep}{5pt}
\begin{tabular*}{\textwidth}{@{\extracolsep{\fill}}>{\raggedright\arraybackslash}p{0.13\textwidth}>{\centering\arraybackslash}p{0.32\textwidth}>{\centering\arraybackslash}p{0.49\textwidth}@{}}
\toprule
\textbf{Task} & \textbf{Task-specific template} & \textbf{Class strings} \\
\midrule
OCTMNIST
& a retinal OCT image showing \emph{class}.
& choroidal neovascularization; diabetic macular edema; drusen; a normal retina \\
RetinaMNIST
& a retinal fundus image showing \emph{class}.
& no diabetic retinopathy; mild diabetic retinopathy; moderate diabetic retinopathy; severe diabetic retinopathy; proliferative diabetic retinopathy \\
BreastMNIST
& a breast ultrasound image showing \emph{class}.
& malignant breast tissue; normal or benign breast tissue \\
BloodMNIST
& a microscopy image of \emph{class}.
& a basophil; an eosinophil; an erythroblast; an immature granulocyte; a lymphocyte; a monocyte; a neutrophil; a platelet \\
PathMNIST
& a colon histopathology image of \emph{class}.
& adipose tissue; background tissue; tissue debris; infiltrating lymphocytes; mucus; smooth muscle; normal colonic mucosa; normal colonic stroma; colonic adenocarcinoma epithelium \\
DermaMNIST
& a dermatoscopic image of \emph{class}.
& actinic keratosis or intraepithelial carcinoma; basal cell carcinoma; a benign keratosis; dermatofibroma; melanoma; a melanocytic nevus; a vascular skin lesion \\
TissueMNIST
& a kidney cortex microscopy image of \emph{class}.
& a collecting duct; a distal tubule; glomerular endothelial cells; interstitial endothelial cells; a leukocyte; a podocyte; a proximal tubule; a thick ascending limb \\
PCam
& a hematoxylin-and-eosin histopathology patch showing \emph{class}.
& sentinel lymph-node tissue without metastatic tumor in the central region; sentinel lymph-node tissue with metastatic tumor in the central region \\
\bottomrule
\end{tabular*}
\caption{Task-specific templates and class strings for the fixed text
prototypes.}
\label{tab:prompt_templates}
\end{table*}

\section{Proof of the Local Projection-Drift Bound}

Using the notation of the main-paper proposition, let
$\boldsymbol{\nu}=\mathbf{G}_{\ell,d}\boldsymbol{\mu}$ denote the historical
residual at a stored representative.

\begin{proof}[Proof of the main-paper proposition]
The actual projection difference separates into fixed-input residual drift and
upstream activation drift:
\begin{align}
\mathbf{p}_{\ell,t}-\mathbf{p}_{\ell,d}
={}&(\mathbf{G}_{\ell,t}-\mathbf{G}_{\ell,d})\mathbf{h}_{\ell,d}
\nonumber\\
&+(\mathbf{W}_{\ell}+\mathbf{G}_{\ell,t})
(\mathbf{h}_{\ell,t}-\mathbf{h}_{\ell,d}).
\end{align}
For the first term, adding and subtracting the residuals at
$\boldsymbol{\mu}$ gives
\begin{align}
(\mathbf{G}_{\ell,t}-\mathbf{G}_{\ell,d})\mathbf{h}_{\ell,d}
={}&\mathbf{G}_{\ell,t}\boldsymbol{\mu}-\boldsymbol{\nu}\nonumber\\
&+(\mathbf{G}_{\ell,t}-\mathbf{G}_{\ell,d})
(\mathbf{h}_{\ell,d}-\boldsymbol{\mu}).
\end{align}
The triangle inequality and submultiplicativity of the spectral norm applied
to these two identities give the stated projection-drift bound.
\end{proof}

The preceding proof uses the pre-quantization representative
$\boldsymbol{\mu}$ and residual
$\boldsymbol{\nu}=\mathbf{G}_{\ell,d}\boldsymbol{\mu}$. Let
$Q_{\mathrm{FP16}}$ denote componentwise storage in FP16. The implementation
stores $\widehat{\boldsymbol{\mu}}=Q_{\mathrm{FP16}}(\boldsymbol{\mu})$
together with the FP16 residual $\widehat{\boldsymbol{\nu}}$ obtained by
mixed-precision evaluation. Thus
$\widehat{\boldsymbol{\nu}}-\boldsymbol{\nu}$ includes both evaluation and storage
error. Repeating the same argument gives the implementation-aware form
\begin{equation}
\begin{aligned}
\left\|
\mathbf{p}_{\ell,t}-\mathbf{p}_{\ell,d}
\right\|_2
\leq\;&
\left\|
\mathbf{G}_{\ell,t}\widehat{\boldsymbol{\mu}}
-\widehat{\boldsymbol{\nu}}
\right\|_2
+\left\|\widehat{\boldsymbol{\nu}}-\boldsymbol{\nu}\right\|_2\\
&+
\left(
\|\mathbf{G}_{\ell,t}\|_2+\|\mathbf{G}_{\ell,d}\|_2
\right)\\
&\quad\cdot
\|\mathbf{h}_{\ell,d}-\boldsymbol{\mu}\|_2
+\|\mathbf{G}_{\ell,t}\|_2
\|\widehat{\boldsymbol{\mu}}-\boldsymbol{\mu}\|_2\\
&+
\left(\|\mathbf{W}_{\ell}\|_2+\|\mathbf{G}_{\ell,t}\|_2\right)
\|\mathbf{h}_{\ell,t}-\mathbf{h}_{\ell,d}\|_2 .
\end{aligned}
\label{eq:quantized_layer_drift}
\end{equation}
The first term is the stored-point mismatch optimized by the implementation.
The second term captures residual evaluation and storage error, the third is
the class-level coverage error, and the fourth captures activation
quantization. The final term is upstream activation drift, which can persist
beyond the first adapted block.

LRM stores one mean CLS entry and one mean patch entry for each class.
Applying the main-paper bound separately to the CLS and
patch entries gives one bound for each token type. In the exact-storage bound,
the memory loss and Residual Calibration
control the stored-point term, while the coverage term measures the
approximation introduced by class-level compression. The latter decreases when
a stored activation lies closer to the historical activation of interest.
Equation~\ref{eq:quantized_layer_drift} adds the two numerical-storage terms.
It also retains the trajectory term caused by upstream activation drift.

\section{Residual Calibration Analysis}

Write $\mathbf{X}=\mathbf{G}^{\top}$ and
$\widetilde{\mathbf{X}}=\widetilde{\mathbf{G}}_{\ell,t}^{\top}$. The
unconstrained calibration objective in the main paper becomes
\begin{equation}
f(\mathbf{X})=
\|\mathbf{X}-\widetilde{\mathbf{X}}\|_F^2
+\beta\|\mathbf{H}_{\ell}\mathbf{X}-\mathbf{V}_{\ell}\|_F^2.
\label{eq:supp_calibration_objective}
\end{equation}
Its gradient is
\begin{equation}
\nabla f(\mathbf{X})=
2(\mathbf{X}-\widetilde{\mathbf{X}})
+2\beta\mathbf{H}_{\ell}^{\top}
(\mathbf{H}_{\ell}\mathbf{X}-\mathbf{V}_{\ell}).
\end{equation}
Setting the gradient to zero gives
\begin{equation}
(\mathbf{I}+\beta\mathbf{H}_{\ell}^{\top}\mathbf{H}_{\ell})
\mathbf{X}
=\widetilde{\mathbf{X}}
+\beta\mathbf{H}_{\ell}^{\top}\mathbf{V}_{\ell},
\end{equation}
and hence the closed-form solution stated in the main paper. Because $\beta>0$ and
$\mathbf{I}+\beta\mathbf{H}_{\ell}^{\top}\mathbf{H}_{\ell}$ is positive
definite, the unconstrained minimizer is unique.

The joint query/value LoRA map must have rank at most $r$. Let
$\mathbf{G}_{\ell,t}^{\star}=\mathbf{U}\boldsymbol{\Sigma}\mathbf{R}^{\top}$
be an SVD and define
\begin{equation}
\mathbf{G}_{\ell,t}^{\mathrm{cal}}
=\Pi_r(\mathbf{G}_{\ell,t}^{\star})
=\mathbf{U}_r\boldsymbol{\Sigma}_r\mathbf{R}_r^{\top}.
\label{eq:supp_rank_projection}
\end{equation}
The Eckart--Young--Mirsky result gives
\begin{equation}
\|\mathbf{G}_{\ell,t}^{\star}
-\mathbf{G}_{\ell,t}^{\mathrm{cal}}\|_F^2
=\sum_{j>r}\sigma_j^2,
\label{eq:supp_svd_tail}
\end{equation}
so this is the closest rank-$r$ map to the unconstrained solution in
Frobenius norm. It remains exactly representable by the shared-down-projection
LoRA: choose the stacked query/value up-projection as
$\mathbf{U}_r\boldsymbol{\Sigma}_r$ and the down-projection as
$\mathbf{R}_r^{\top}$, with the fixed residual scale absorbed into either
factor. Thus, truncation satisfies the LoRA rank constraint.

The induced increase in memory residual is bounded by
\begin{equation}
\begin{aligned}
\|\mathbf{H}_{\ell}\mathbf{G}_{\ell,t}^{\mathrm{cal}\top}
-\mathbf{V}_{\ell}\|_F
\leq{}&
\|\mathbf{H}_{\ell}\mathbf{G}_{\ell,t}^{\star\top}
-\mathbf{V}_{\ell}\|_F\\
&+\|\mathbf{H}_{\ell}\|_2
\left(\sum_{j>r}\sigma_j^2\right)^{1/2}.
\end{aligned}
\label{eq:supp_calibration_error}
\end{equation}
The implementation accepts this rank-$r$ map when its measured memory error is
no larger than that of the EMA-smoothed LoRA. The acceptance test therefore
ensures non-increasing error on the stored pairs; its scope is this measured
memory error.

\section{Conditional Comparison with LoRA Regularizers}

For a method $m$, write the right-hand side of the main-paper local bound as
$B_m=\epsilon_{\mathrm{mem},m}+R_m$, where
$\epsilon_{\mathrm{mem},m}=\|\mathbf{G}_{\ell,t}^{m}\boldsymbol{\mu}
-\boldsymbol{\nu}\|_2$ and $R_m$ collects coverage, upstream activation
drift, and operator-norm terms. For two methods $a$ and $b$,
\begin{equation}
B_a-B_b=
(\epsilon_{\mathrm{mem},a}-\epsilon_{\mathrm{mem},b})+(R_a-R_b).
\label{eq:supp_method_bound_comparison}
\end{equation}
Therefore, smaller stored-point mismatch yields a tighter local bound when the
remaining terms are equal or no larger. LRM directly optimizes
$\epsilon_{\mathrm{mem}}$ through historical residual matching. InfLoRA's
update-subspace constraint and KeepLoRA's residual-subspace construction can
instead affect $R_m$ or reduce the mismatch indirectly.
Equation~\ref{eq:supp_method_bound_comparison} isolates this objective-level
distinction; end-to-end forgetting depends on all terms.

\section{Conditional Cross-Block Propagation}

The previous result concerns one LoRA residual map. A conditional extension
connects this local control to the final visual feature. Reindex the $N$ maps from
the common input of the adapted suffix to the unnormalized visual output as
$\mathbf{F}_{0,j},\ldots,\mathbf{F}_{N-1,j}$ under model state $j$. These maps
include the remaining Transformer blocks and the frozen final readout. Let
$\mathbf{u}_{0,j}$ be their common input,
$\mathbf{u}_{\ell+1,j}=\mathbf{F}_{\ell,j}(\mathbf{u}_{\ell,j})$, and
$\mathbf{u}_{N,j}=\mathbf{v}_j$, the unnormalized final visual feature.

Assume each current map is $K_\ell$-Lipschitz on the states joining the
historical and current trajectories:
\begin{equation}
\left\|
\mathbf{F}_{\ell,t}(\boldsymbol{\xi})
-\mathbf{F}_{\ell,t}(\boldsymbol{\zeta})
\right\|_2
\leq K_\ell\|\boldsymbol{\xi}-\boldsymbol{\zeta}\|_2 .
\label{eq:block_lipschitz}
\end{equation}
For an adapted map, assume its fixed-input change is bounded by
\begin{equation}
\left\|
\mathbf{F}_{\ell,t}(\mathbf{u}_{\ell,d})
-\mathbf{F}_{\ell,d}(\mathbf{u}_{\ell,d})
\right\|_2
\leq S_\ell\varepsilon_\ell ,
\label{eq:block_sensitivity}
\end{equation}
where $\varepsilon_\ell$ is a projection-drift bound from
the main-paper proposition, aggregated over the protected tokens
at block $\ell$. The coefficient $S_\ell$ captures the local sensitivity of
the complete block map to these query and value perturbations.
For a frozen map that is identical in both model states, define
$S_\ell\varepsilon_\ell=0$.

\begin{proposition}
\label{prop:block_propagation}
Let $e_\ell=\|\mathbf{u}_{\ell,t}-\mathbf{u}_{\ell,d}\|_2$ and suppose
$e_0=0$, as the prefix before the adapted suffix is frozen. The final
unnormalized feature drift satisfies
\begin{equation}
\|\mathbf{v}_t-\mathbf{v}_d\|_2=e_N
\leq
\sum_{\ell=0}^{N-1}
S_\ell\varepsilon_\ell
\prod_{b=\ell+1}^{N-1}K_b .
\label{eq:block_propagation}
\end{equation}
\end{proposition}

\begin{proof}
Inserting the current map evaluated at the historical input gives
\begin{align}
e_{\ell+1}
&\leq
K_\ell e_\ell+
\left\|
\mathbf{F}_{\ell,t}(\mathbf{u}_{\ell,d})
-\mathbf{F}_{\ell,d}(\mathbf{u}_{\ell,d})
\right\|_2\\
&\leq K_\ell e_\ell+S_\ell\varepsilon_\ell .
\end{align}
Repeatedly applying this recurrence from $e_0=0$ yields
Equation~\ref{eq:block_propagation}.
\end{proof}

If $\|\mathbf{v}_d\|_2,\|\mathbf{v}_t\|_2\geq\eta>0$ and
$\mathbf{z}_j=\mathbf{v}_j/\|\mathbf{v}_j\|_2$, then
\begin{equation}
\|\mathbf{z}_t-\mathbf{z}_d\|_2
\leq
\min\left\{2,\frac{2\|\mathbf{v}_t-\mathbf{v}_d\|_2}{\eta}\right\}
=:\varepsilon_z .
\label{eq:normalization_bound}
\end{equation}
This follows by adding and subtracting
$\mathbf{v}_d/\|\mathbf{v}_t\|_2$ and applying the reverse triangle
inequality.

\begin{corollary}
\label{cor:margin}
For a historical sample with label $y$, define its cosine margin as
\begin{equation}
m_d=
\mathbf{z}_d^\top\mathbf{w}^{\mathrm{text}}_{d,y}
-\max_{c\neq y}
\mathbf{z}_d^\top\mathbf{w}^{\mathrm{text}}_{d,c} ,
\end{equation}
where the maximum is over $c\in\{1,\ldots,C_d\}\setminus\{y\}$.
The historical prediction is preserved whenever $m_d>2\varepsilon_z$.
\end{corollary}

\begin{proof}
Every text prototype has unit norm, so each cosine logit changes by at most
$\varepsilon_z$. The correct logit can decrease by $\varepsilon_z$ and the
largest competing logit can increase by $\varepsilon_z$, leaving a new margin
of at least $m_d-2\varepsilon_z$.
\end{proof}

This conditional extension holds under the stated sensitivity and Lipschitz
assumptions.

\section{Implementation and Memory Details}

Throughout all tables, resident state counts additional adaptation parameters
required at inference, while persistent state counts auxiliary information
retained across training stages. Temporary optimizer state, gradients, and
current-task buffers are excluded. A parameter copy is counted as four bytes
when stored in FP32.

\subsection{Internal LoRA Configuration}

The backbone is the BiomedCLIP ViT-B/16 checkpoint released as
\url{microsoft/BiomedCLIP-PubMedBERT_256-vit_base_patch16_224}.
Its visual encoder contains 12 Transformer blocks with token dimension
$p=768$. The frozen output of block 8 is cached, and only the final four
blocks are trained. All original visual parameters remain frozen.

The coupled Q/V parameterization and parameter count are given in the main
paper. In the fused projection, the key-update rows are fixed to zero. The
down-projection uses Kaiming-uniform initialization, and both query and value
up-projections start at zero.

\subsection{Current-Sample Output Construction}

For task $t>1$, the normalized pre-update features defined in the main paper
are materialized once and discarded when task training ends. With at most 2,000
training samples and 512-dimensional FP16 features, peak output storage
is 2,048,000 bytes, or 1.95 MiB. The procedure uses the current model and
current-task images, retaining no previous model copy or earlier-task images. Temporary
output storage is reported separately from persistent continual memory
because it exists only while the corresponding images are already
available.

\subsection{Historical Residual Memory Construction}

The class-level activation--residual pairs defined in the main paper are
serialized as contiguous FP16 tensors indexed by task, class, adapted layer,
and token type. They are constructed only from training activations; no other
historical tensors are retained.

\subsection{Optimization Details}

LRM and the basic matched controls use Adam, batch size 32, seven epochs per
task, learning rate $10^{-3}$, and weight decay $10^{-4}$. Mixed precision uses
bfloat16 for forward computation. Method-specific exceptions for the recent
baselines are stated below.
All methods use the same deterministic resize and CLIP normalization without
image augmentation or early stopping. Training examples are shuffled within
each task or domain loader using the paired run seed.
LRM uses prototype temperature $0.01$, current-sample coefficient
$\lambda_p=2$, residual-memory coefficient $\lambda_m=0.25$,
exponential moving average decay $0.9$, and calibration weight
$\gamma=0.1$. This configuration and the training length are selected from the
validation manifests. Every complete-order comparison uses the five task
orders defined in the task-order section, with seeds 42 through 46 for each
order. The fixed five-task BiomedCLIP comparison uses the canonical five-task
prefix.
The EMA shadow is initialized from the current LoRA at the beginning of each
task, updated after every optimizer step, copied back before Residual
Calibration, and discarded after the task.
The component and storage-matched ablations use seeds 42 through 46. Each
ablation compares variants under one identical schedule.

The validation search covers training lengths $\{5,7,8\}$, ranks
$\{8,16,32\}$, the $4\times3$ grid
$\lambda_m\in\{0.1,0.25,0.5,1\}$ and
$\lambda_p\in\{0.5,1,2\}$, exponential moving average decays
$\{0,0.5,0.9,0.99\}$, and calibration weights $\{0,0.1\}$. The loss-weight
grid is screened on validation seeds 42--44; a prespecified reference, both
backbone-specific screen winners, and the shared screen winner are confirmed
on validation seeds 45--46. Mean validation accuracy across all five seeds
selects $\lambda_p=2$ and $\lambda_m=0.25$ on both BiomedCLIP and QuiltNet.
The remaining sweeps select seven epochs, rank 32, decay 0.9, and calibration
weight 0.1. Baseline searches use
EWC weights $\{1,10,100,1000\}$ and LwF weights $\{1,5,10,20\}$; the selected
values are 1000 and 5. Final test evaluation uses only the configurations
selected by these validation searches.

\begin{table}[t]
\centering
\small
\setlength{\tabcolsep}{2.2pt}
\begin{tabular*}{\columnwidth}{@{\extracolsep{\fill}}cccc@{}}
\toprule
$\lambda_m$ & $\lambda_p$ & \textbf{BiomedCLIP} & \textbf{QuiltNet} \\
\midrule
$0.25$ & $0.5$ & $86.37\pm0.52$ & $88.27\pm0.66$ \\
$0.25$ & $1.0$ & $86.33\pm0.44$ & $88.49\pm0.77$ \\
$0.50$ & $2.0$ & $85.93\pm0.22$ & $88.59\pm0.52$ \\
$0.25$ & $2.0$ & $\mathbf{86.40\pm0.39}$ & $\mathbf{88.73\pm0.92}$ \\
\bottomrule
\end{tabular*}
\caption{Validation accuracy of the four confirmed loss-weight candidates
(\%, mean $\pm$ sample SD over seeds 42--46).}
\label{tab:lambda_selection}
\end{table}

Table~\ref{tab:lambda_selection} selects the same default on both backbones.

All hyperparameters are selected on validation data. In the five-order
aggregation, the 5-, 7-, and 8-task columns evaluate the first five tasks, the
first seven tasks, and all eight tasks of each complete order, respectively.

\section{Five-Task BiomedCLIP Retention Details}

Table~\ref{tab:supp_biomedclip_main} reports the complete five-task
BiomedCLIP retention results for the fixed canonical prefix. It complements
the five-order stage aggregation in the main paper and uses a different
evaluation unit.

\begin{table}[t]
\centering
\small
\setlength{\tabcolsep}{1.4pt}
\begin{tabular*}{\columnwidth}{@{\extracolsep{\fill}}lccc@{}}
\toprule
\textbf{Method} & \textbf{Final Avg.} & \textbf{Avg. BWT} & \textbf{Forgetting} \\
\midrule
\multicolumn{4}{@{}l}{\textit{References and controls}} \\
Frozen & $37.75\pm0.00$ & $0.00\pm0.00$ & $0.00\pm0.00$ \\
Unconstrained & $82.29\pm1.71$ & $-2.52\pm1.72$ & $4.04\pm1.86$ \\
Offline Joint & $81.49\pm1.48$ & -- & -- \\
\addlinespace[2pt]
\multicolumn{4}{@{}l}{\textit{Existing continual methods}} \\
EWC & $71.33\pm2.89$ & $-16.12\pm2.89$ & $17.83\pm2.79$ \\
LwF & $82.42\pm0.84$ & $-1.39\pm1.46$ & $2.60\pm1.41$ \\
Pooled latent replay & $82.63\pm1.22$ & $-2.04\pm1.67$ & $3.06\pm1.76$ \\
InfLoRA & $79.32\pm0.49$ & $-3.04\pm0.57$ & $3.78\pm0.55$ \\
PLAN & $83.71\pm0.39$ & $-2.65\pm0.78$ & $3.67\pm0.79$ \\
EWC-LoRA & $63.40\pm0.63$ & $-0.14\pm1.36$ & $1.48\pm0.92$ \\
KeepLoRA & $82.11\pm0.32$ & $+0.19\pm0.14$ & $\mathbf{0.18\pm0.16}$ \\
DualLoRA & $81.79\pm0.62$ & $\mathbf{+1.43\pm1.88}$ & $0.63\pm0.52$ \\
\addlinespace[2pt]
\multicolumn{4}{@{}l}{\textit{Proposed method}} \\
\textbf{LRM} & $\mathbf{84.15\pm0.59}$ & $-0.13\pm0.63$ & $1.32\pm0.43$ \\
\bottomrule
\end{tabular*}
\caption{Five-task canonical-prefix BiomedCLIP comparison (\%, mean $\pm$ SD
over seeds 42--46). Bold marks the best continual result.}
\label{tab:supp_biomedclip_main}
\end{table}

Relative to pooled latent replay, LRM improves final accuracy
by 1.52 points and lowers forgetting by 1.74 points.

\section{Task-Order Robustness Details}

The order study uses the complete eight-task QuiltNet stream, five paired seeds
per order, and the locked hyperparameters from the main comparison. The five
orders are:
\begin{enumerate}
    \item Canonical: OCT, Retina, Breast, Blood, Path, Derma, Tissue, PCam;
    \item Reverse: PCam, Tissue, Derma, Path, Blood, Breast, Retina, OCT;
    \item PCam-first: PCam, OCT, Retina, Breast, Blood, Path, Derma, Tissue;
    \item PCam-middle: OCT, Retina, Breast, PCam, Blood, Path, Derma, Tissue;
    \item Interleaved: Path, OCT, PCam, Retina, Blood, Breast, Tissue, Derma.
\end{enumerate}
Canonical places PCam eighth; Reverse and PCam-first place it first;
PCam-middle and Interleaved place it fourth and third, respectively.

\begin{table*}[t]
\centering
\small
\setlength{\tabcolsep}{2.5pt}
\begin{tabular*}{\textwidth}{@{\extracolsep{\fill}}lccccc@{}}
\toprule
\textbf{Method} & \textbf{Canonical} & \textbf{Reverse} & \textbf{PCam-first} & \textbf{PCam-middle} & \textbf{Interleaved} \\
\midrule
Offline Joint & $80.15\pm1.02$ & $80.53\pm0.23$ & $79.80\pm1.19$ & $80.50\pm0.84$ & $79.60\pm0.92$ \\
\addlinespace[2pt]
EWC & $63.45\pm1.78$ & $58.02\pm3.10$ & $59.47\pm0.55$ & $62.69\pm0.85$ & $71.66\pm1.71$ \\
LwF & $69.44\pm1.96$ & $71.04\pm2.75$ & $70.03\pm1.20$ & $65.21\pm1.75$ & $67.62\pm6.87$ \\
Pooled replay & $70.48\pm1.15$ & $73.50\pm1.71$ & $69.79\pm0.64$ & $70.72\pm2.72$ & $70.75\pm1.37$ \\
InfLoRA & $76.32\pm0.78$ & $73.14\pm2.04$ & $75.85\pm0.60$ & $77.20\pm0.79$ & $77.18\pm0.70$ \\
PLAN & $61.03\pm1.16$ & $60.68\pm5.02$ & $64.52\pm3.15$ & $62.25\pm4.10$ & $58.88\pm3.02$ \\
EWC-LoRA & $55.34\pm2.14$ & $44.77\pm2.00$ & $52.63\pm2.29$ & $56.25\pm1.44$ & $63.58\pm2.28$ \\
KeepLoRA & $75.91\pm0.58$ & $77.02\pm0.88$ & $76.37\pm0.66$ & $76.43\pm0.54$ & $77.01\pm1.45$ \\
DualLoRA & $75.52\pm1.46$ & $75.59\pm1.38$ & $75.84\pm1.48$ & $73.65\pm1.87$ & $75.28\pm1.43$ \\
\textbf{LRM} & $\mathbf{79.61\pm0.80}$ & $\mathbf{78.46\pm0.66}$ & $\mathbf{77.68\pm0.86}$ & $\mathbf{79.26\pm1.15}$ & $\mathbf{78.09\pm0.76}$ \\
\bottomrule
\end{tabular*}
\caption{Final average accuracy in each QuiltNet task order (\%). Entries show
mean $\pm$ sample SD over seeds 42--46. Offline Joint is a pooled-data
reference; bold marks the best continual method within each order.}
\label{tab:supp_order_accuracy}
\end{table*}

\begin{table}[t]
\centering
\small
\setlength{\tabcolsep}{1.4pt}
\begin{tabular*}{\columnwidth}{@{\extracolsep{\fill}}lccc@{}}
\toprule
\textbf{Method} & \textbf{Final Avg.} & \textbf{Avg. BWT} & \textbf{Forgetting} \\
\midrule
Frozen & $24.06\pm0.07$ & $0.00\pm0.00$ & $0.00\pm0.00$ \\
Unconstrained & $52.19\pm3.19$ & $-32.79\pm3.73$ & $32.93\pm3.82$ \\
Offline Joint & $80.12\pm0.41$ & -- & -- \\
EWC & $63.06\pm5.31$ & $-19.88\pm5.69$ & $20.19\pm5.70$ \\
LwF & $68.67\pm2.30$ & $-13.80\pm2.72$ & $14.14\pm2.79$ \\
Pooled latent replay & $71.05\pm1.43$ & $-11.35\pm1.68$ & $11.75\pm1.82$ \\
InfLoRA & $75.94\pm1.67$ & $-3.65\pm1.20$ & $3.95\pm1.15$ \\
PLAN & $61.47\pm2.09$ & $-20.16\pm2.55$ & $20.32\pm2.61$ \\
EWC-LoRA & $54.52\pm6.79$ & $-3.90\pm1.36$ & $4.60\pm1.00$ \\
KeepLoRA & $76.55\pm0.47$ & $-3.14\pm1.09$ & $3.67\pm0.97$ \\
DualLoRA & $75.18\pm0.88$ & $-3.41\pm0.17$ & $3.80\pm0.19$ \\
\textbf{LRM} & $\mathbf{78.62\pm0.80}$ & $\mathbf{-2.81\pm0.52}$ & $\mathbf{3.20\pm0.62}$ \\
\bottomrule
\end{tabular*}
\caption{Performance across five task orders (\%). Each entry is the mean and
sample SD across the five order-level means; each order mean itself averages
five paired seeds. Bold marks the best continual method; Offline Joint is a
pooled-data reference.}
\label{tab:supp_order_aggregate}
\end{table}

Moving PCam earlier reveals order sensitivity while LRM remains first among the
continual methods. Final PCam accuracy is $87.88\pm0.87\%$ when PCam is last,
$86.11\pm1.67\%$ under Reverse, and $86.34\pm1.49\%$ under PCam-first. The
corresponding final average accuracies are $79.61\pm0.80\%$,
$78.46\pm0.66\%$, and $77.68\pm0.86\%$. These results show comparative
robustness alongside measurable order sensitivity.

\begin{table}[t]
\centering
\small
\begin{tabular*}{\columnwidth}{@{\extracolsep{\fill}}lcc@{}}
\toprule
\textbf{Order} & \textbf{Final PCam} & \textbf{Final Avg.} \\
\midrule
Canonical (PCam last) & $87.88\pm0.87$ & $79.61\pm0.80$ \\
Reverse (PCam first) & $86.11\pm1.67$ & $78.46\pm0.66$ \\
PCam-first & $86.34\pm1.49$ & $77.68\pm0.86$ \\
\bottomrule
\end{tabular*}
\caption{LRM results for the PCam placements analyzed in the text (\%, mean
$\pm$ sample SD over seeds 42--46).}
\label{tab:supp_lrm_pcam}
\end{table}

QuiltNet exposes each attention layer through PyTorch
\texttt{MultiheadAttention} rather than BiomedCLIP's fused QKV linear module.
The QuiltNet implementation constructs the same packed query and value
low-rank update and adds it to QuiltNet's input-projection matrix; key and
output projections remain frozen. KeepLoRA retains gradient-subspace
initialization and stage-wise merging, and InfLoRA retains its task branches
and DualGPM update. PLAN preserves its proactive basis allocation,
DualLoRA preserves its orthogonal and dynamically gated residual branches, and
pooled replay uses the same storage-matched latent representation. LRM adapts
query and value projections in the final four visual blocks; recent baselines
retain the placements documented in their implementation descriptions.

\section{Baseline Implementations}

The matched controls use the final four visual blocks and the same fixed text
prototype classifier. LRM uses a coupled query/value LoRA, while recent
baselines retain their documented projection placements and depths.
Method-specific optimizers and
factor organizations follow their original formulations; the remaining
training settings are shared. LRM,
Unconstrained, EWC, LwF, and pooled replay use one rank 32 coupled Q/V LoRA.
Recent controls retain their defining subspace, merging, regularization, or
branch-allocation mechanisms. EWC-LoRA additionally retains its original K/V
placement, all-block adaptation, rank, and optimization schedule. Per-stage
rank, final resident rank, and persistent auxiliary state are reported
separately.

Table~\ref{tab:implementation_provenance} records the implementation source for
every continual method in the main comparison. Each method uses the same
backbone, classifier, and data partitions. Source-specific placement, rank,
and training schedules define each cited method's configuration. Public author code provides
the defining update and memory mechanisms at the listed revision;
PLAN and DualLoRA follow their published equations. Reported values come from
new runs in this experimental setting.

\begin{table}[t]
\centering
\small
\setlength{\tabcolsep}{2.0pt}
\begin{tabular*}{\columnwidth}{@{\extracolsep{\fill}}>{\raggedright\arraybackslash}p{0.24\columnwidth}>{\centering\arraybackslash}p{0.34\columnwidth}>{\centering\arraybackslash}p{0.32\columnwidth}@{}}
\toprule
\textbf{Method} & \textbf{Implementation source} & \textbf{Fixed revision} \\
\midrule
EWC, LwF & Original equations & Original papers \\
Pooled latent replay & In-repository control & Current source release \\
InfLoRA & Official port & \texttt{e08b00e} \\
PLAN & Paper reproduction & ICCV 2025 paper \\
EWC-LoRA & Official port & \texttt{d007ef5} \\
KeepLoRA & Official v1 port & \texttt{a17f9c2} \\
DualLoRA & Paper reproduction & CVPRW 2026 paper \\
\bottomrule
\end{tabular*}
\caption{Implementation provenance for the main continual-learning methods.}
\label{tab:implementation_provenance}
\end{table}

\subsection{Frozen and Offline References}

Frozen applies the unchanged image encoder and fixed text prototypes to every
task. In the five-task canonical-prefix BiomedCLIP table, Offline Joint trains
one rank 32 Q/V LoRA on the union of the five prefix training sets. In the
eight-task QuiltNet main comparison, it instead trains on the union of all
eight training sets. Both use validation-selected configurations. The
five-task BiomedCLIP loader interleaves domain minibatches for five
passes. The eight-task QuiltNet loader instead uses task-balanced sampling,
cycling smaller loaders so that each task receives approximately the same
share of 4,290 updates over 10 epochs. LRM uses 3,003 updates over seven
sequential passes per task. Sequential BWT and forgetting are undefined for
pooled training, so Offline Joint serves as a joint-data reference rather than
a compute-matched continual method.

\subsection{Unconstrained LoRA Adaptation}

Unconstrained adaptation trains the single LoRA using prototype
cross-entropy with zero auxiliary state and zero residual-memory entries.

\subsection{Learning without Forgetting}

Learning without Forgetting retains the immediately preceding LoRA as
a frozen teacher for the next task. Current-task
features from the teacher are matched with squared Euclidean distance
using validation-selected weight 5. The teacher is replaced after each task. It requires
one additional 0.295 million parameter LoRA, stored in FP32 for 1.12 MiB of
persistent auxiliary state.

\subsection{Elastic Weight Consolidation}

Elastic Weight Consolidation computes a diagonal Fisher estimate after
each task and stores both the parameter snapshot and Fisher diagonal.
The validation-selected penalty weight is 1000. Five tasks require 11.25 MiB of FP32
parameter and Fisher state.

\subsection{EWC-LoRA}

EWC-LoRA follows the authors' implementation of low-rank weight
regularization~\cite{zheng2026revisiting} at commit \texttt{d007ef5}. It
inserts task-local rank-30 LoRA branches into the key and value projections of
all 12 visual blocks. After each task, an online empirical Fisher is computed
for the composed low-rank update. The task-local factors are then accumulated
into the resident LoRA before the next branch is initialized. We retain the
published five-epoch schedule, learning rate $5\times10^{-4}$, Fisher decay 1,
and regularization weight $10^7$. The classifier uses the same frozen
biomedical text prototypes as every method. The reported EWC-LoRA configuration
uses its documented K/V implementation.

\subsection{Storage-Matched Pooled Latent Replay}

This control stores class-balanced FP16 features from selected historical
samples. Each entry contains the CLS token and a $2\times2$ adaptive average
pool of the block-8 patch tokens. Every task receives at most the number of
bytes that LRM uses for that task's activation-residual pairs. This budget
stores 132 feature maps after five tasks, using 1,015,080 bytes compared with
LRM's 1,032,192 bytes. Later stages sample these features and apply prototype
cross-entropy for their original tasks. The control uses the same rank 32
LoRA, current-sample support term, moving average, optimizer, and schedule as
LRM. It is a storage-matched latent-replay baseline using compact internal
representations.

\subsection{PLAN}

PLAN is implemented from the published equations and algorithm~\cite{wang2025plan}.
Each task receives a rank 32 output factor
whose fixed input factor selects rows from a standard orthogonal basis. The
remaining basis directions model possible future updates. For every
mini-batch, a first-order $\ell_2$ perturbation with radius 0.01 is applied in
that unallocated subspace before optimizing the current output factor. A
50-step frequency window records the least sensitive directions and selects
the basis rows used by the next task.

The published key/value placement is retained, and the learned classifier is
replaced by frozen text prototypes. All task branches are retained and summed
at inference. The implementation
preserves PLAN's standard-basis allocation, future-subspace perturbation, and
sensitivity-based selection.

\subsection{KeepLoRA}

The KeepLoRA control follows the public v1 implementation at commit
\texttt{a17f9c2}~\cite{luo2026keeplora}. At each stage, singular vectors of the
current loss gradient initialize fixed LoRA input factors after projection away
from principal activation directions retained from previous tasks. Only the
output factors are optimized. The initialized update is first subtracted from
the backbone, so adding the new branch leaves the pre-update function unchanged;
the trained update is then merged into the backbone after the stage. Streaming
activation covariance updates the historical subspaces without retaining old
images.

The evaluated KeepLoRA configuration retains its source-defined visual-and-text
Q/K/V/O placement and prompt/classifier organization. Its rank-16 branches use
$\alpha/r$ scaling with $\alpha=1$, historical activation threshold 0.99, and
visual/text initialization thresholds 0.85/0.2. Five-task results use the task
sequence defined above and seeds 42 through 46. The merged branch leaves no
resident adaptation module at inference, while its activation subspaces form
the persistent auxiliary state.

\subsection{DualLoRA}

DualLoRA is implemented from its reported orthogonal branch, residual
branch, feature-subspace projection, and input-dependent dynamic memory
mechanisms~\cite{chen2026duallora}. Two orthogonal branches learn directions
outside the retained feature bases. After each stage, their updates are merged
into the frozen attention weights and their new feature directions augment the
bases. The residual branch is projected into the most recent value-feature
subspace. At inference, dynamic memory infers weights over stored task
subspaces from the input attention support and applies the accumulated residual
mapping; the common task-aware evaluation supplies the relevant class set.

The reported row retains the paper's K/V placement with rank 10 per branch and
uses the common fixed text prototypes.
Replacing the final four attention
blocks with zero-initialized DualLoRA blocks produces identical logits and
predictions to the frozen tail in the equivalence audit.

\subsection{InfLoRA}

The InfLoRA implementation follows the official DualGPM mechanism from commit
\texttt{e08b00e} of the authors' repository. Each task receives a low-rank
branch whose input factor is initialized from an interference-reducing
covariance subspace and then frozen; only the output factor is optimized. In the
common experimental setting, the official key/value insertion is retained in
the final four visual blocks, and the learned classifier is replaced by the
common frozen text prototypes. CLS and mean-patch
activations estimate each block's covariance. The reported configuration assigns
rank 32 to every task and retains all five branches, totaling 1.475 million
resident adaptation parameters after five tasks.

\subsection{Independent LoRAs for Each Task}

The Per-Task reference trains a fresh rank 32 LoRA for every task and
selects the corresponding model using known task identity. It stores 1.475
million trainable parameters across five LoRAs and has zero backward transfer
by construction. Across seeds 42 through 46, Per-Task obtains
$83.40\pm1.77\%$ final average accuracy, compared with $84.15\pm0.59\%$ for
LRM. Per-Task isolates task updates, while LRM transfers knowledge through
one 0.295-million-parameter LoRA and one shared inference model.

\section{Post-Hoc Drift Diagnostics}

\begin{figure}[ht]
\centering
\includegraphics[width=\columnwidth]{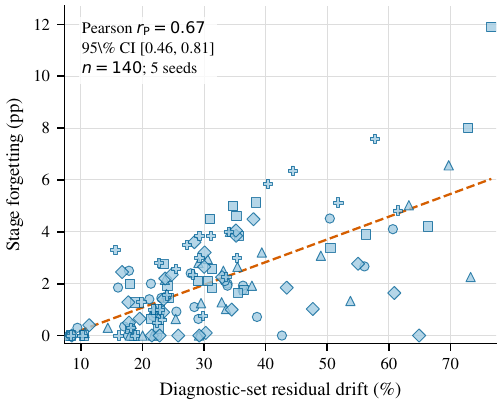}
\caption{Residual drift versus stage forgetting for 140 historical-task/later-stage
observations from eight-task QuiltNet-B/32. Marker shapes distinguish five
seeds, and the dashed line is a least-squares fit. The interval is a
seed-cluster bootstrap 95\% confidence interval for Pearson $r_{\mathrm{P}}$.}
\label{fig:supp_residual_drift}
\end{figure}

\subsection{Residual Drift and Forgetting}

Figure~\ref{fig:supp_residual_drift} visualizes the
residual-drift association reported in the main paper. The diagnostic set is
used only after training and never affects optimization or model selection.

\bibliography{references}